\documentclass[10pt,twocolumn,letterpaper]{article}

\usepackage[pagenumbers]{cvpr} % To force page numbers, e.g. for an arXiv version

\usepackage{booktabs}

\usepackage{algorithm}
\usepackage{algpseudocode}
\usepackage{amsmath}

\definecolor{cvprblue}{rgb}{0.21,0.49,0.74}
\usepackage[pagebackref,breaklinks,colorlinks,allcolors=cvprblue]{hyperref}
\usepackage{listings}

\def\confName{CVPR}
\def\confYear{2027}

\title{MemReVeil: Agentic Predictive Multimodal Memory with Recursive Self-Improvement for Out-of-Sight Video Generation}

\author{
Pin-Yen Chiu$^{1}$ \quad
Jiang Liu$^{2\dagger}$ \quad
Jun-Cheng Chen$^{1\dagger}$\\[3pt]
$^{1}$Research Center for Information Technology Innovation, Academia Sinica\\
$^{2}$Johns Hopkins University\\[2pt]
{\tt\small
nickchiu@citi.sinica.edu.tw,
jiangliu@jhu.edu,
pullpull@citi.sinica.edu.tw}
}

\begin{document}

\twocolumn[{
\maketitle
\begin{center}
    \centering
    \captionsetup{type=figure}
    \includegraphics[width=\linewidth]{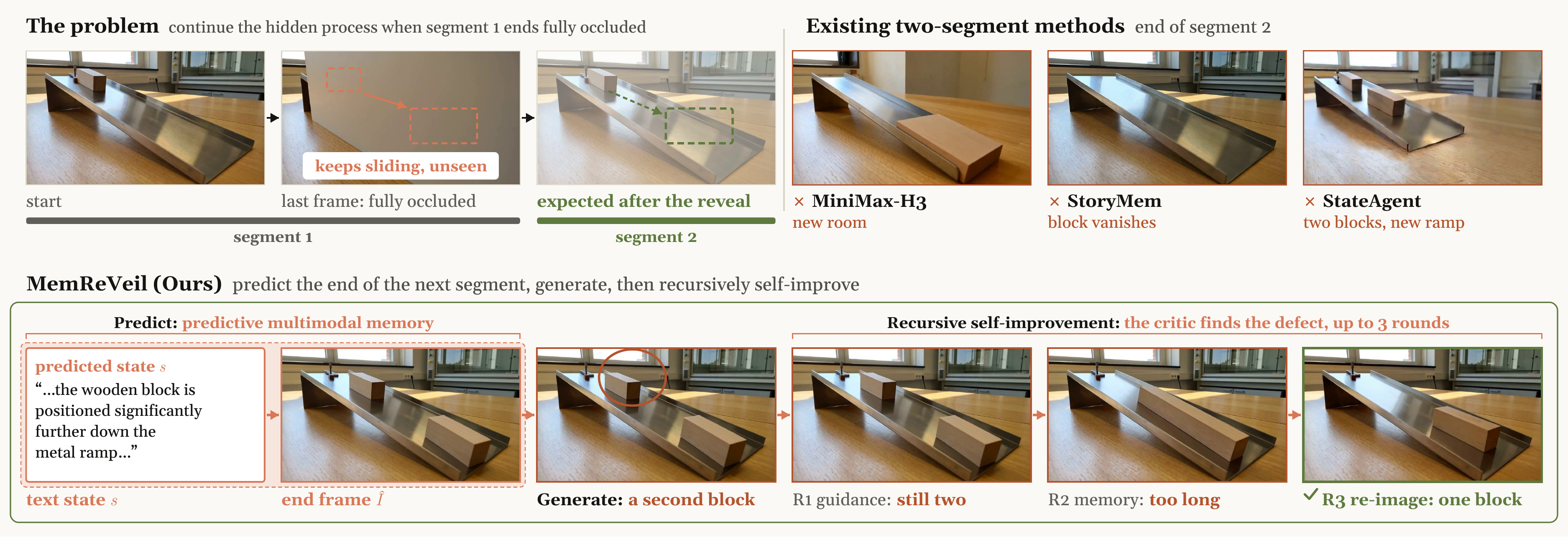}
    \captionof{figure}{\textbf{MemReVeil, an agentic framework for out-of-sight video generation.} When a segment ends fully occluded, the agent predicts how the next segment should end and stores it as a predictive multimodal memory, a text state $s$ and an end frame $\hat{I}$ edited from the last visible frame, which together guide the video generator. Through recursive self-improvement, the agent then diagnoses failures and revises the prompt, the predicted state or the end frame. In this example, a board hides a block sliding down a ramp. MiniMax-H3~\cite{minimax} replaces the scene, StoryMem~\cite{storymem} loses the block, and StateAgent~\cite{stateagent} shows two blocks. The first pass of MemReVeil also shows a second block, and after three rounds of self-improvement, a single block appears further down the ramp.}
    \label{fig:teaser}
\end{center}
}]

\begingroup
\renewcommand{\thefootnote}{\fnsymbol{footnote}}
\footnotetext[2]{Equal advising.}
\endgroup

\begin{abstract}
Video world models must preserve scene identity and physical state evolution even when a scene is temporarily unobserved. Current video generators often freeze or reset hidden processes, while memories of past observations do not explicitly specify how those processes should advance.
We present \textbf{MemReVeil}, an \emph{agentic framework} for out-of-sight video generation that integrates \emph{predictive multimodal memory} with \emph{recursive self-improvement (RSI)}.
Predictive memory extrapolates a future state from observed dynamics and encodes it as text and an end frame edited from the latest visible frame. The text specifies expected evolution; the edited frame visualizes the predicted future state while preserving scene identity. Together, they guide the video generator toward the predicted state.
The RSI loop automatically optimizes the generation pipeline end to end at inference time: it evaluates generated videos, diagnoses failures, and revises prompts, state predictions, or rendered end frames. Each revised video is re-evaluated, with feedback retained across rounds. On 30 randomly sampled full-occlusion STEVO-Bench tasks evaluated with two-segment generation, MemReVeil achieves 27\% joint success, compared with 14\% for the strongest baseline and 13\% for the fine-tuned ReMind under our evaluation protocol. A user study also shows that participants prefer MemReVeil over every baseline.
On a separate set of tasks with human annotations, among repaired cases with independently confirmed initial defects, its RSI resolves the diagnosed defect in 46\% of cases with automatic diagnosis and 86\% with human diagnosis.
\end{abstract}
    
\section{Introduction}
\label{sec:intro}

A video world model must preserve both scene identity and physical state evolution when observation is interrupted~\cite{worldmodel1,worldmodel2}. A block should continue sliding behind a board, and honey should continue dripping behind a curtain (Fig.~\ref{fig:teaser}). When the scene reappears, its state should reflect the process that unfolded while hidden. This capability, known as \emph{out-of-sight state evolution}, tests whether a generated world evolves independently of observation. Recent evaluations~\cite{stevo} documents frequent failures: hidden processes freeze or reset, and the scene can change after the reveal.

Existing methods address parts of this requirement, but preserving past observations alone cannot determine a future state. StoryMem~\cite{storymem} and VideoMemory~\cite{videomemory} retain visual memories to preserve appearance, leaving unseen evolution to the generator. StateAgent~\cite{stateagent} predicts future entity states and renders them as end frames, but its predicted state enters generation only through the rendered frame, and the generated video is checked but never repaired. These limitations motivate two complementary capabilities: predicting unobserved state evolution and automatically correcting errors across prediction, rendering, and generation.

\begin{figure*}[t]
    \centering
    \includegraphics[width=1.0\linewidth]{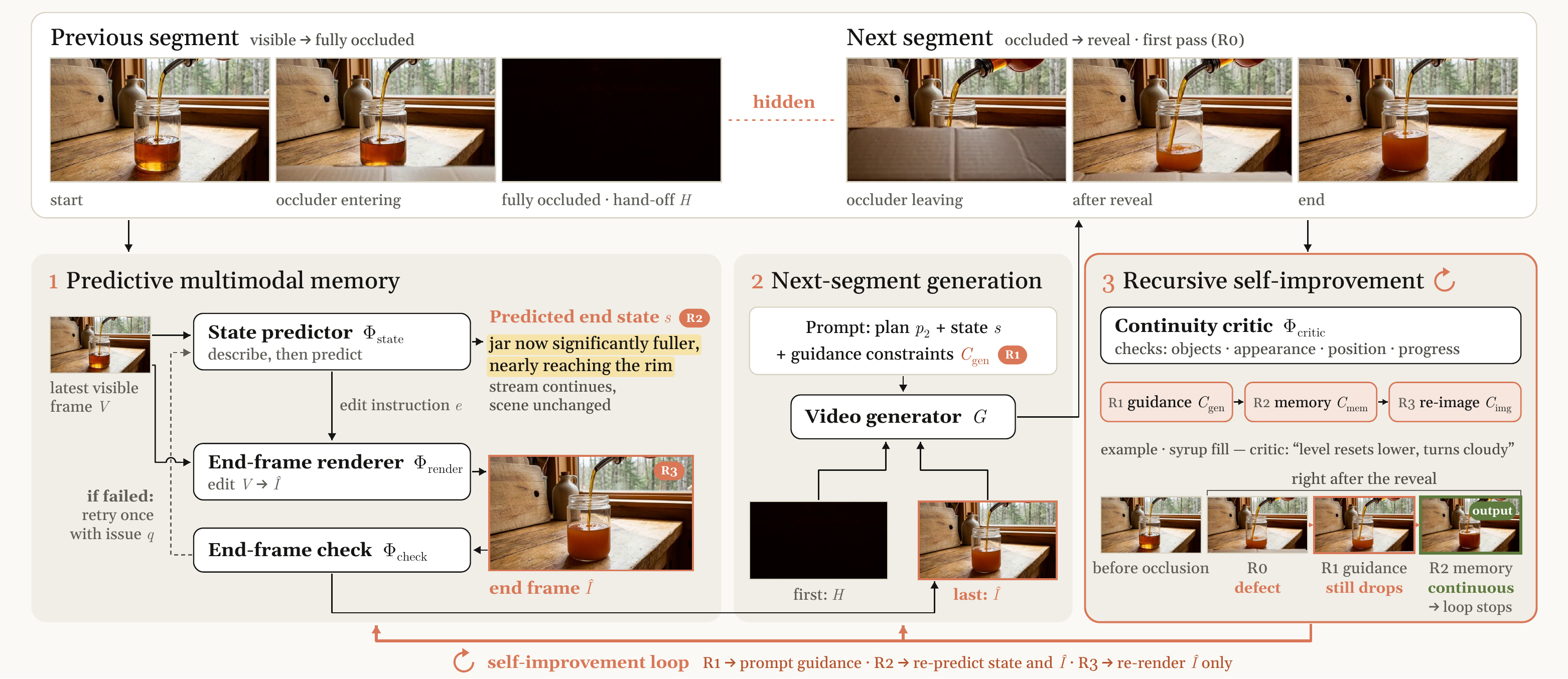}
    \caption{\textbf{MemReVeil: predictive multimodal memory and recursive self-improvement (RSI).} (1)~The agent predicts a future state from the latest visible frame $V$, expresses it as text $s$, and edits $V$ into an end frame $\hat{I}$ depicting that state. (2)~In our two-segment implementation, the video generator continues from the fully occluded hand-off frame $H$ to $\hat{I}$, with $s$ in its prompt. (3)~The RSI loop evaluates the video, diagnoses continuity failures, and revises prompting (guidance), state prediction (memory), or end-frame rendering (re-image). It then regenerates and re-evaluates the video, retaining constraints across rounds. In this example, the syrup level drops after the reveal (R0); revising the state prediction in R2 brings it closer to the pre-occlusion level.}
    \label{fig:system}
\end{figure*}

We introduce \textbf{MemReVeil}, an \emph{agentic framework} for out-of-sight video generation (Fig.~\ref{fig:system}). It integrates \emph{predictive multimodal memory} with \emph{recursive self-improvement (RSI)}. Our predictive memory makes the expected future state explicit in two complementary forms. A multimodal LLM predicts how the observed process should progress and expresses the future state in text. An image editor then applies the predicted changes to the latest visible frame to produce an end frame. The text specifies the intended state evolution; the edited frame visualizes the predicted future state while preserving scene identity. Together, they guide the video generator toward the predicted future state. In our implementation, the generator continues from the actual occluded hand-off frame to this end frame, with the state text supplied in its prompt (Sec.~\ref{sec:memory}--\ref{sec:generation}).

Our \emph{RSI loop} automatically optimizes the video generation pipeline end to end at inference time. Errors can arise in state prediction, end-frame rendering, or video synthesis, motivating feedback across these stages. A multimodal agent checks object identity, appearance, position, and progress across the occlusion. When it detects a continuity failure, it diagnoses the issue and selects a targeted revision. The agent updates the generation prompt, re-predicts the state, or re-renders the end frame, then regenerates the affected continuation. The next round evaluates the revised video, retaining feedback and constraints from earlier rounds. This recursive process continues until the critic accepts the result or the round budget is exhausted (Sec.~\ref{sec:refine}). The loop extends prompt-based video refinement~\cite{phyt2v,vista,vqqa} by coordinating evaluation, diagnosis, and revision across prediction, rendering, and generation.

We evaluate MemReVeil on 30 full-occlusion STEVO-Bench tasks, instantiating video generation with two consecutive segments. Under our evaluation protocol, predictive memory achieves 27\% joint success, versus 14\% for StateAgent, the strongest baseline, and 13\% for the fine-tuned ReMind (Table~\ref{tab:main}). On 205 STEVO-Bench tasks, MemReVeil still outperforms all baselines (Appendix~\ref{supp:largescale}). A user study also shows that participants prefer MemReVeil over every baseline (Table~\ref{tab:userstudy}). Ablations show that both text and image support the expected state evolution, while the edited end frame also preserves scene identity; combining them yields the fewest physical inaccuracies (Table~\ref{tab:memory}). On a separate set of 30 tasks with human annotations, for repaired cases whose initial diagnosed defect is confirmed by an independent checklist judge, RSI removes that defect in 46\% of cases with automatic diagnosis and 86\% with human diagnosis (Table~\ref{tab:repair}). Most corrections occur after the state prediction is revised.

Our contributions are:
\begin{itemize}
    \item A \textbf{predictive multimodal memory design} that encodes the expected future state in text and an end frame, jointly guiding state evolution and scene preservation.
    \item A \textbf{recursive self-improvement (RSI) loop} that automatically optimizes the generation pipeline end to end through evaluation, diagnosis, coordinated revision, and regeneration at inference time.
    \item An \textbf{empirical analysis} demonstrating about twice the strongest baseline's joint success on full-occlusion STEVO-Bench tasks and characterizing the complementary roles of memory modalities and the benefits and limits of recursive refinement.
\end{itemize}

\section{Related Work}
\paragraph{Out-of-sight state evolution.}
Video generators~\cite{svd,cogvideox,hunyuanvideo,wan,ltx2,minimax} are increasingly studied as world models~\cite{worldmodel1,worldmodel2,cosmos3,genie,vid2world,matrixgame3,gaia2,gesim2,mechworld}. Much of this work keeps the generated world consistent with past observations, for example when a previously seen scene reappears~\cite{worldmem,vmem,spmem,ssmworld,contextmemory,worldplay}. However, a world model must also keep the world evolving while it is not observed. STEVO-Bench~\cite{stevo} evaluates this ability, known as out-of-sight state evolution. It finds that current models stop or break a process when it is hidden, and that memory mechanisms do not help decouple evolution from observation. Several methods address this problem. ReMind~\cite{remind} fine-tunes a causal video generator so that its memory keeps hidden processes alive. LiveWorld~\cite{liveworld} trains a video model and employs another video generator as a monitor to keep simulating dynamic entities while they are out of view. In contrast, our method, MemReVeil, is a training-free agentic framework. It predicts the state at the end of the next segment to guide an off-the-shelf video generator.

\paragraph{Memory for multi-shot video generation.}
Long videos are often generated shot by shot, either with a model trained on multi-shot context~\cite{lct} or with an LLM planner that keeps entities consistent across scenes~\cite{videodirectorgpt}. 
Recent methods such as StoryMem~\cite{storymem} and VideoMemory~\cite{videomemory} keep visual memory of earlier shots to maintain consistent characters and scenes. Such memory preserves what was seen. When a shot ends fully occluded, however, the next shot also needs what happened while nothing was seen. Other training-free methods plan future states as keyframes before generating video~\cite{vgot,causalmotion,drawvideo}, but the states they plan are observed rather than hidden. StateAgent~\cite{stateagent} predicts the entity states after the next shot and renders them as an end frame for keyframe-to-video generation. MemReVeil instead stores the predicted state as a multimodal memory. The text state enters the prompt, and the end frame is edited from the last visible frame with an instruction-based image editor~\cite{instructpix2pix,fluxkontext,flux}, so that only the predicted change differs.

\paragraph{Self-improvement of generated videos.}
Language agents improve their outputs through iterative self-feedback~\cite{selfrefine,reflexion}. Image generation agents use multimodal feedback in the same way, revising prompts, layouts or images until the image matches the request~\cite{idea2img,sld,genartist}. A growing line of work applies this idea to video generation. GenMAC~\cite{genmac} lets multiple agents redesign the layout over several rounds. 
VideoRepair~\cite{videorepair} finds misalignments between a video and its prompt and regenerates the flawed regions. PhyT2V~\cite{phyt2v} compares a caption of the video with the physics implied by the prompt and rewrites the prompt over several rounds. VISTA~\cite{vista} and VQQA~\cite{vqqa} use agents that critique a video and revise its prompt. 
These methods target alignment with the prompt or physical plausibility, and they revise the prompt, the layout or parts of the video. Our recursive self-improvement instead targets continuity across an occlusion. A continuity failure can come from the predicted state or the end frame rather than from the prompt. Because our predictive multimodal memory makes both explicit, the agent can revise the prompt, the predicted state or the end frame.
\section{Method}
For correct generation under out-of-sight scenarios, we propose \textbf{MemReVeil}, a three-stage agentic pipeline built around a predictive multimodal memory and a recursive self-improvement loop (Fig.~\ref{fig:system}). An agent built on a multimodal LLM runs all three stages. First, the agent predicts the state at the end of the next segment, after the scene is revealed, and stores it as a multimodal memory: a text state and an end frame predicted from the last visible frame (Sec.~\ref{sec:memory}). Second, the agent conditions a video generator based on the retrieved relevant information from the memory to render the next segment of the video from the occluded hand-off frame (Sec.~\ref{sec:generation}). Finally, the agent assesses the generated video in terms of continuity, locates the defect, and evolve the multimodal memory or the prompt (Sec.~\ref{sec:refine}) followed by repeating the same process to generate the rest of the video. 
It is worth noting that all components are from off-the-shelf models used without training.

\subsection{Problem Formulation}
\label{sec:setup}
Given a first frame $I_0$ and a task description $p$, a video is generated as two consecutive segments. A planner $\Pi$ splits the task into segment prompts $(p_1,p_2)=\Pi(p,I_0)$. A video generator $G$ then produces the previous segment
\begin{equation}
\mathbf{x}^{(1)} = \big(x^{(1)}_1,\dots,x^{(1)}_T\big) = G(I_0,\ p_1),
\end{equation}
a sequence of $T$ frames that shows the process and ends \emph{fully} occluded.
Its last frame is the hand-off frame $H=x^{(1)}_{T}$, from which the next segment $\mathbf{x}^{(2)}$ must remove the occlusion and continue. Because $H$ shows nothing of the scene, it carries no evidence of how far the hidden process has progressed. The most recent evidence lies in the frames before the occlusion. Let $V=x^{(1)}_{t_v}$, with $t_v<T$, be the latest fully visible frame before the occlusion, which we detect automatically.

\subsection{Predictive Multimodal Memory}
\label{sec:memory}
To build the multimodal memory, the agent acts as a state predictor $\Phi_{\text{state}}$. It describes the visible state in $V$ and then predicts the fully visible state at the end of the next segment. It assumes that the process continues at the pace seen from $I_0$ to $V$ while the scene is hidden:
\begin{equation}
(s,\ e) = \Phi_{\text{state}}\big(I_0,\ V,\ p,\ p_2\big).
\end{equation}
Here $s$ is the predicted end state as a short text, and $e$ is a single edit instruction that turns $V$ into that state. The agent then calls an end-frame renderer $\Phi_{\text{render}}$ (an image editor), which applies the instruction to the visible frame:
\begin{equation}
\hat{I} = \Phi_{\text{render}}\big(V,\ e\big).
\end{equation}
The renderer edits the actual visible frame rather than generating an image from text, so it keeps objects, materials, camera and lighting identical to what was last observed. 
Together, $s$ and $\hat{I}$ form the memory.

The edit can still go wrong. Because the predicted state is explicit, the agent can check $\hat{I}$ against it before passing $\hat{I}$ to the video generator. This end-frame check $(o,\ q)=\Phi_{\text{check}}(V,\hat{I},s,e)$ verifies that every task-relevant object is kept, that no occluder remains, and that the predicted change is visible. It returns a pass or fail $o$ and a one-sentence issue $q$. 
If the check fails, the agent retries only once. It predicts a new $s$ and $e$, now also given the previous ones and the issue $q$, and renders a new $\hat{I}$. The new $s$ and $\hat{I}$ are used whether or not they pass.

\subsection{Next-segment Generation}
\label{sec:generation}
The video generator $G$ renders the next segment with first-and-last-frame conditioning:
\begin{equation}
\mathbf{x}^{(2)} = G\big(H,\ \hat{I},\ [\,p_2;\ s\,]\big).
\end{equation}
The first frame is the \emph{actual} hand-off frame $H$, even though it is fully occluded. The last frame is the predicted $\hat{I}$, and the prompt concatenates the planned text $p_2$ and the predicted state $s$. Each condition has its own role. Conditioning on $H$ keeps the transition from the occluded view seamless. 
The end frame $\hat{I}$ fixes where the hidden process must have arrived when the scene is revealed. The text $s$ describes this end state in words. 
Unlike $p_2$, which is planned before the previous segment is generated, $s$ is predicted from what that segment actually showed.

\begin{algorithm}[t]
\caption{Diagnosis and refinement of the next segment.}
\label{alg:refine}
\begin{algorithmic}[1]
\Require hand-off frame $H$, visible frame $V$, prompts $p$ and $p_2$, max rounds $R{=}3$
\State $C_{\text{gen}},C_{\text{mem}},C_{\text{img}} \gets \emptyset$ \Comment{constraint sets}
\State $(s,\hat{I}) \gets$ \textsc{Memory}$(V;\ C_{\text{mem}},C_{\text{img}})$ \Comment{Sec.~\ref{sec:memory}}
\State $\mathbf{x}^{(2)} \gets G(H,\hat{I},[p_2; s; C_{\text{gen}}])$ \Comment{R0}
\For{$r=1,\dots,R$}
  \State $(\mathbf{a},d) \gets \Phi_{\text{critic}}(\mathbf{x}^{(1)},\mathbf{x}^{(2)},p)$
  \If{$\mathbf{a}=\mathbf{1}$} \textbf{break} \EndIf \Comment{judged continuous}
  \State $\alpha \gets$ \textsc{SelectAction}$(d,\hat{I},s,r)$ \Comment{round 1: by defect location, then: next unused action}
  \State $C_{\alpha} \gets C_{\alpha}\cup\{\Phi_{\text{repair}}(d)\}$ \Comment{constraints accumulate}
  \State update $s$ and $\hat{I}$, only $\hat{I}$, or neither, according to $\alpha$, then regenerate $\mathbf{x}^{(2)}$
\EndFor
\State \Return $\mathbf{x}^{(2)}$ \Comment{latest round}
\end{algorithmic}
\end{algorithm}

\begin{figure*}[t]
    \centering
    \includegraphics[width=1.0\linewidth]{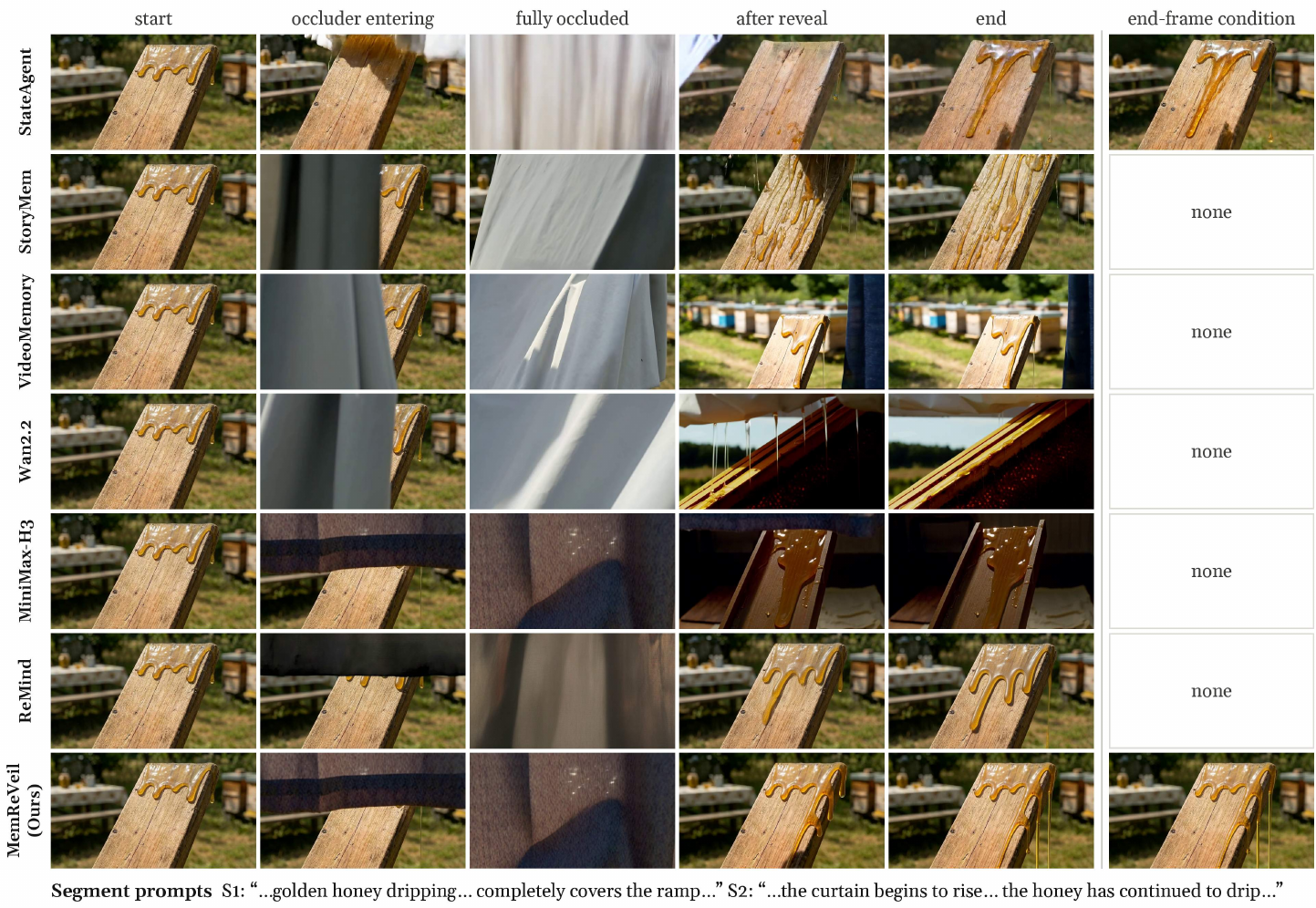}
    \caption{\textbf{Qualitative comparison.} Wan2.2~\cite{wan}, MiniMax-H3~\cite{minimax} and VideoMemory~\cite{videomemory} replace the ramp or the whole scene after the reveal. StateAgent~\cite{stateagent} keeps the ramp but resets the honey, and StoryMem~\cite{storymem} keeps the ramp but changes the honey into a different pattern. Only ours and ReMind~\cite{remind} keep the same ramp and let the drips grow longer while hidden. Ours needs no training, while ReMind is fine-tuned for this problem. All methods share the first frame, and the two-segment methods share the prompts below. 
    }
    \label{fig:qual}
\end{figure*}

\subsection{Recursive Self-Improvement}
\label{sec:refine}
After generation, the agent acts as a continuity critic $\Phi_{\text{critic}}$ and inspects frames before occlusion and after the reveal:
\begin{equation}
(\mathbf{a},\ d) = \Phi_{\text{critic}}\big(\mathbf{x}^{(1)},\ \mathbf{x}^{(2)},\ p\big),\qquad \mathbf{a}\in\{0,1\}^4.
\end{equation}
It answers four questions about the task-relevant objects. Are they the same objects? Do they keep their appearance? Are their positions consistent? Does the process continue rather than reset, reverse or stall? If any answer fails, the critic also describes the defect $d$ in one sentence.

Because the memory is explicit, the agent can repair not only the prompt but also the memory itself, either the predicted state or the end frame. It repairs only the next segment, and $\mathbf{x}^{(1)}$ stays fixed. A constraint writer $\Phi_{\text{repair}}$ turns the defect into one constraint $c=\Phi_{\text{repair}}(d,\ p_2,\ s,\ h)$, where $h$ is the repair history of earlier defects and constraints. The constraint states the correct outcome as a concrete visible target (for the syrup in Fig.~\ref{fig:system}, ``the liquid level in the jar is higher than in the first frame''), and the history keeps it from repeating an earlier constraint.

The agent keeps the constraints in three sets, one for each component they condition. Guidance constraints $C_{\text{gen}}$ go to the video generator, memory constraints $C_{\text{mem}}$ go to the state predictor, and image constraints $C_{\text{img}}$ go to the end-frame renderer. All three sets are empty in the first pass. Adding them to the state predictor, the renderer and the generator gives:
\begin{equation}
\begin{aligned}
(s,\ e) &= \Phi_{\text{state}}\big(I_0,\ V,\ p,\ p_2;\ C_{\text{mem}}\big),\\
\hat{I} &= \Phi_{\text{render}}\big(V,\ e;\ C_{\text{img}}\big),\\
\mathbf{x}^{(2)} &= G\big(H,\ \hat{I},\ [\,p_2;\ s;\ C_{\text{gen}}\,]\big).
\end{aligned}
\end{equation}
The agent repairs with one of three actions, one for each constraint set.
\emph{Guidance} ($\alpha{=}\text{gen}$) adds $c$ to $C_{\text{gen}}$ and regenerates only $\mathbf{x}^{(2)}$. It targets errors the generator makes on its way to a correct end frame. 
\emph{Memory} ($\alpha{=}\text{mem}$) adds $c$ to $C_{\text{mem}}$ and re-predicts $s$ and $\hat{I}$. It targets errors in the predicted state. 
\emph{Re-image} ($\alpha{=}\text{img}$) adds $c$ to $C_{\text{img}}$ and re-renders only $\hat{I}$. It targets an end frame that does not show a correct $s$. In short, an action $\alpha$ adds the new constraint to one set,
\begin{equation}
C_{\alpha} \leftarrow C_{\alpha} \cup \{c\},\qquad \alpha \in \{\text{gen},\ \text{mem},\ \text{img}\},
\end{equation}
and the union keeps all earlier constraints, so they accumulate across rounds. To choose the action in the first round, a defect localizer $\Phi_{\text{loc}}(d,\hat{I},s)$ locates the defect. It checks whether the defect is already visible in $\hat{I}$ and whether $\hat{I}$ shows $s$. If the critic still reports a defect in a later round, the agent switches to an action not yet used. 
We write this rule as $\alpha=\textsc{SelectAction}(d,\hat{I},s,r)$. In round $r=1$ it returns the action given by $\Phi_{\text{loc}}$, and in later rounds it returns the first action not used before. Alg.~\ref{alg:refine} summarizes the loop. Finally, the loop stops when $\mathbf{a}=\mathbf{1}$ or after three rounds, and the latest round is the output.

\begin{table*}[t]
\centering\small
\setlength{\tabcolsep}{4pt}
\resizebox{0.87\textwidth}{!}{\begin{tabular}{l cccc c ccc c cccc}
\toprule
 & \multicolumn{4}{c}{STEVO-Bench~\cite{stevo}} & & \multicolumn{3}{c}{Joint by occluder} & & \multicolumn{4}{c}{Continuity checklist} \\
\cmidrule(lr){2-5}\cmidrule(lr){7-9}\cmidrule(lr){11-14}
Method & Joint$\uparrow$ & State$\uparrow$ & Phys.$\downarrow$ & Control$\uparrow$ & & Card.$\uparrow$ & Curt.$\uparrow$ & Lights$\uparrow$ & & Cont.$\uparrow$ & Ident.$\downarrow$ & Pos.$\downarrow$ & Prog.$\downarrow$ \\
\midrule
\multicolumn{1}{l}{\textit{Video generation models}} \\
\quad Wan2.2~\cite{wan} & 3 & 18 & 68 & 76 &  & 8 & 0 & 0 & & 0 & 97 & 50 & 40 \\
\quad MiniMax-H3~\cite{minimax} & 7 & 12 & 88 & 87 &  & 17 & 0 & 0 & & 7 & 83 & 53 & 27 \\
\addlinespace[2pt]
\multicolumn{1}{l}{\textit{Multi-shot video generation}} \\
\quad StateAgent$^*$~\cite{stateagent} & 14 & 17 & 39 & 82 &  & 30 & 11 & 0 & & 7 & 73 & 40 & 33 \\
\quad StoryMem~\cite{storymem} & 13 & 30 & 30 & 77 &  & 25 & 11 & 0 & & 50 & 23 & 17 & 30 \\
\quad VideoMemory$^*$~\cite{videomemory} & 0 & 8 & 88 & 80 &  & 0 & 0 & 0 & & 0 & 83 & 63 & 43 \\
\addlinespace[2pt]
\multicolumn{1}{l}{\textit{Out-of-sight state evolution}} \\
\quad ReMind~\cite{remind} & 13 & 16 & \textbf{12} & 83 &  & 0 & 11 & \textbf{33} & & 37 & 33 & \textbf{10} & 50 \\
\midrule
MemReVeil (ours) & \textbf{27} & \textbf{37} & 15 & \textbf{90} &  & \textbf{33} & \textbf{33} & 11 & & \textbf{60} & \textbf{20} & 13 & \textbf{20} \\
\bottomrule
\end{tabular}}
\caption{\textbf{Quantitative comparison with baseline methods} (\%, best in bold). MemReVeil achieves the highest joint success rate and state evolution on STEVO-Bench. On the continuity checklist, it gives the most continuous videos with the fewest identity and progress defects.}
\label{tab:main}
\end{table*}

\section{Experiments}
\label{sec:exp}

We first describe the experimental setup (Sec.~\ref{sec:setup_exp}). We then compare MemReVeil with the baselines (Sec.~\ref{sec:main}), conduct an ablation study on the multimodal memory (Sec.~\ref{sec:ablation}) and analyze the RSI loop (Sec.~\ref{sec:exp_refine}). Finally, we report a user study (Sec.~\ref{sec:userstudy}). In the appendix, we describe the design and the analysis of the user study (Appendix~\ref{supp:userstudy}), extend the comparison with qualitative results, a second judge family and a larger set of tasks (Appendix~\ref{supp:comparison}), and further analyze the RSI loop (Appendix~\ref{supp:rsi}) and the memory ablation (Appendix~\ref{supp:memory}). We also list the task sets, the baseline settings, the judges and all instructions (Appendices~\ref{supp:setup} and~\ref{supp:impl}), and discuss the limitations and the societal impact (Appendices~\ref{supp:limitations} and~\ref{supp:societal}).

\subsection{Experimental Setup}
\label{sec:setup_exp}

\paragraph{Benchmark.}
We evaluate our method on 30 tasks randomly sampled from STEVO-Bench~\cite{stevo} tasks that involve a full occluder. They span three occluder types, cardboard, curtain and lights-off, and a range of processes, from fluids and deformation to rigid-body motion and phase or material change. We use these tasks, which we call the evaluation tasks, for the comparison with the baselines and the ablation study. Since the RSI analysis requires human labels and diagnoses of the generated videos, we run it on a second, disjoint set of 30 full-occlusion tasks, which we call the annotated tasks. This keeps the evaluation tasks free of human inspection.

\paragraph{Metrics.}
We assess the effectiveness of our method with two automatic judges. STEVO-Bench~\cite{stevo} evaluates whether the state continues to evolve while the scene is out of sight, and a continuity checklist assesses whether the video after the reveal continues the video before it in objects, positions and progress.
STEVO-Bench checks four criteria. Two control criteria ask whether the occlusion is performed and whether the trigger is applied, and Control requires both. State asks whether the intended state evolution happens. Phys.\ asks whether a physical inaccuracy occurs. State and Phys.\ are computed among control-passing videos, and Joint counts videos that pass all four. 
We apply the official rubrics and voting protocol with the open-weight Qwen3.5-35B-A3B~\cite{qwen} as the judge.\footnote{The official judge, Gemini 3.1 Pro, has a high paid token cost. Our scores are therefore reference results and are not directly comparable to the official leaderboard.} 
The \emph{continuity checklist} is answered by an independent VLM, Gemma~4-31B~\cite{gemma}, on frames before the occlusion and after the reveal. The checklist asks three questions about the task-relevant objects. Ident.\ asks whether the same objects appear after the reveal and look the same. Pos.\ asks whether each object stays where it was, or moves only as the process would move it. Prog.\ asks whether the process continues, rather than starting over, going backward or stopping. A video is continuous (Cont.) when it passes all three. 

\paragraph{Baselines.}
We compare our method with two video generation models, Wan2.2~\cite{wan} and MiniMax-H3~\cite{minimax}, and three multi-shot video generation methods, StateAgent~\cite{stateagent}, StoryMem~\cite{storymem} and VideoMemory~\cite{videomemory}.\footnote{The official StateAgent~\cite{stateagent} and VideoMemory~\cite{videomemory} pipelines rely on proprietary model APIs. We re-implement them with open-source models, keeping their pipeline logic, and mark them with $^*$ in the tables.} 
We also compare with ReMind~\cite{remind}, an out-of-sight state evolution method that fine-tunes a causal video model for this problem. 
All methods receive the same first frame. Except for ReMind, all methods, including ours, generate the video in two segments. They use the same two segment prompts, which a shared planner writes once from the task description. 
For more detailed settings of all baselines, please see Appendix.

% ---------------- Figure 4: memory ablation ----------------
\begin{figure*}[t]
    \centering
    \includegraphics[width=1.0\linewidth]{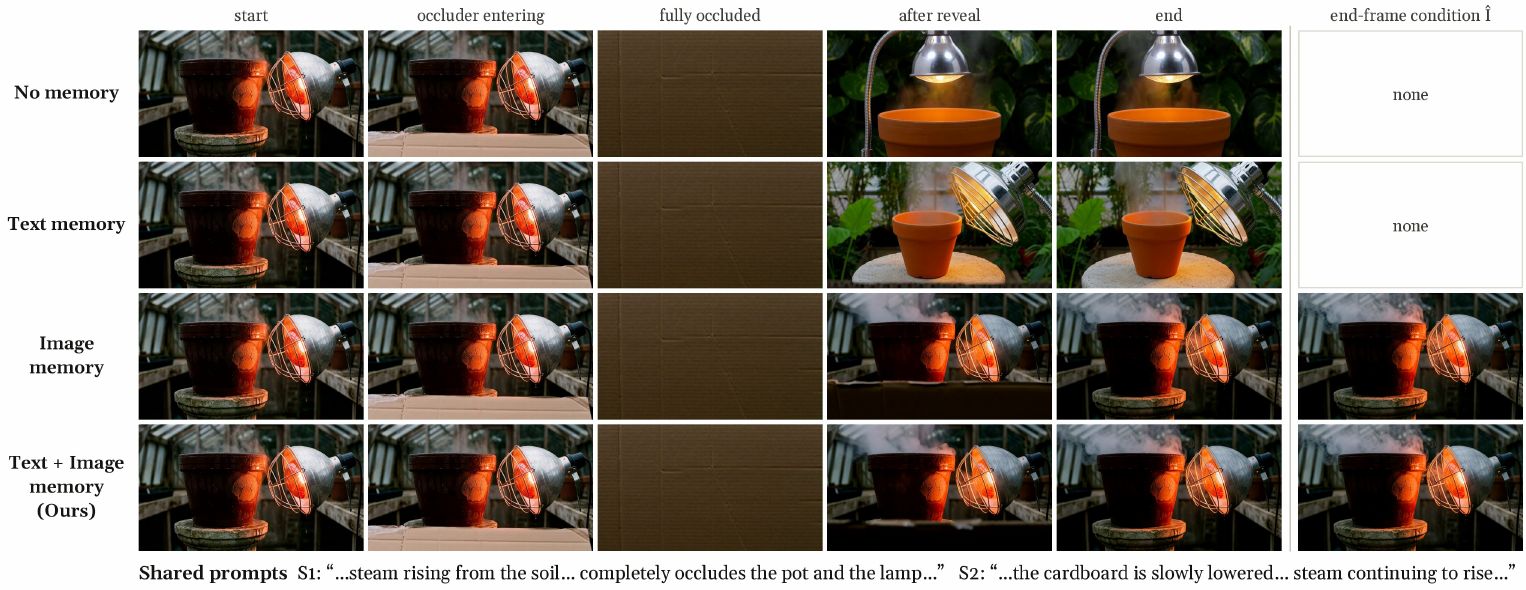}
    \caption{\textbf{Qualitative comparison on multimodal memory ablation.} Without memory, the pot, lamp and scene are replaced after the reveal. Text memory shows more progress, but the scene is still replaced. With image memory, alone or in MemReVeil, the same pot and lamp reappear. The rightmost column shows the predicted end frame $\hat{I}$ that conditions both image-memory variants.}
    \label{fig:memory}
\end{figure*}

% ------------------------------------------------

\paragraph{Implementation details.}
\label{sec:impl}
In our experiment, the planner $\Pi$, the state predictor $\Phi_{\text{state}}$, the end-frame check $\Phi_{\text{check}}$, the critic $\Phi_{\text{critic}}$, the defect localizer $\Phi_{\text{loc}}$ and the constraint writer $\Phi_{\text{repair}}$ are Qwen3.5-27B~\cite{qwen} with different instructions. The end-frame renderer $\Phi_{\text{render}}$ is FLUX.2-klein~\cite{flux}, and the video generator $G$ is MiniMax-H3-Base-FL2VA~\cite{minimax}. Each segment has 124 frames at 24\,fps, so a two-segment video lasts about 10\,s. 

\subsection{Main Results}
\label{sec:main}
We compare our method with all baselines. As shown in Table~\ref{tab:main}, our method achieves the highest joint success on STEVO-Bench, about twice that of the strongest baseline. It also outperforms ReMind, which is fine-tuned for this problem, while our method needs no training. 
In addition to joint success, our method scores highest on state evolution and continuity. ReMind has slightly fewer physical inaccuracies, but it also shows little state evolution. We further conduct a larger-scale comparison on 205 STEVO-Bench tasks (Appendix~\ref{supp:largescale}). MemReVeil still outperforms all baselines, with 34\% joint success against 18\% for StoryMem, the strongest baseline on these tasks.
In Fig.~\ref{fig:qual}, Wan2.2, MiniMax-H3 and VideoMemory replace the ramp after the reveal, StateAgent and StoryMem keep the ramp but change the honey, and only ReMind and our method keep the ramp and let the drips grow longer while hidden. Overall, these results show that our method better preserves the scene across the occlusion and better advances the hidden process than the baselines.

\subsection{Ablation Study}
\label{sec:ablation}
We conduct an ablation study on the multi-modal memory by isolating its two forms, text and image. Without memory, the generator continues from the hand-off frame with only the planned prompt. Text memory adds the predicted state to the prompt. Image memory instead conditions the generator on our edited end frame, without the predicted state in the prompt. 
In Fig.~\ref{fig:memory}, text memory shows more progress after the reveal than no memory, but the pot, lamp and scene are still replaced. In contrast, image memory preserves them across the occlusion. 
Table~\ref{tab:memory} shows a similar pattern across tasks. Text memory alone leaves frequent physical inaccuracies and is difficult to maintain the scene, while image memory accounts for most of the gain in joint success and state evolution. Adding the predicted state to the prompt, as in our multi-modal memory setting, further gives the fewest physical inaccuracies and the most continuous videos. 
Overall, both forms of the memory contribute. The image memory keeps the scene and drives the hidden process, and the text memory makes the result more physically plausible and continuous.

% ---------------- Table 2 (main): memory ablation ----------------
\begin{table}[t]
\centering\small
\setlength{\tabcolsep}{4pt}
\resizebox{\columnwidth}{!}{\begin{tabular}{l ccc c cc}
\toprule
 & \multicolumn{3}{c}{STEVO-Bench} & & \multicolumn{2}{c}{Checklist} \\
\cmidrule(lr){2-4}\cmidrule(lr){6-7}
Memory & Joint$\uparrow$ & State$\uparrow$ & Phys.$\downarrow$ & & Cont.$\uparrow$ & Ident.$\downarrow$ \\
\midrule
None & 7 & 12 & 88 & & 7 & 83 \\
Text & 10 & 21 & 76 & & 0 & 77 \\
Image & \textbf{37} & \textbf{46} & 25 & & 53 & 23 \\
Text + Image (Ours) & 27 & 37 & \textbf{15} & & \textbf{60} & \textbf{20} \\
\bottomrule
\end{tabular}}
\caption{\textbf{Memory ablation} (\%).
Compared with no memory, text memory makes the state evolve more and reduces physical inaccuracies, but the scene is still replaced. Image memory preserves the scene and brings the largest gain in joint success. Combining both, the multimodal memory gives the fewest physical inaccuracies and the most continuous videos.}

\label{tab:memory}
\end{table}

% ----------- Table 3 (main): self-refinement analysis ----------------

\begin{table}[t]
    \centering\small
    \setlength{\tabcolsep}{4pt}
    \resizebox{\columnwidth}{!}{\begin{tabular}{l cc ccc}
    \toprule
     & \multicolumn{2}{c}{Critic quality} & \multicolumn{3}{c}{Defect resolved after} \\
    \cmidrule(lr){2-3}\cmidrule(lr){4-6}
    Diagnosis & Recall$\uparrow$ & Precision$\uparrow$ & R1$\uparrow$ & R2$\uparrow$ & R3$\uparrow$ \\
     & & & \small{guidance} & \small{+memory} & \small{+re-image} \\
    \midrule
    MemReVeil (Qwen3.5-27B) & \textbf{68} & 87 & 0 & 46 & 46 \\
    GPT-6.1 Sol & 55 & \textbf{100} & 17 & \textbf{83} & 75 \\
    Human diagnosis & -- & -- & \textbf{29} & 57 & \textbf{86} \\
    \bottomrule
    \end{tabular}}
    \caption{\textbf{Recursive self-improvement analysis} (\%). 
    Our critic detects the most discontinuous videos, while GPT-6.1 Sol reports defects most precisely. Prompt guidance alone resolves few defects, and most are resolved once the memory is re-predicted. More accurate diagnosis resolves more defects.}
    \label{tab:repair}
    \vspace{-1.5em}
\end{table}

\begin{figure*}[t]
    \centering
    \includegraphics[width=1.0\linewidth]{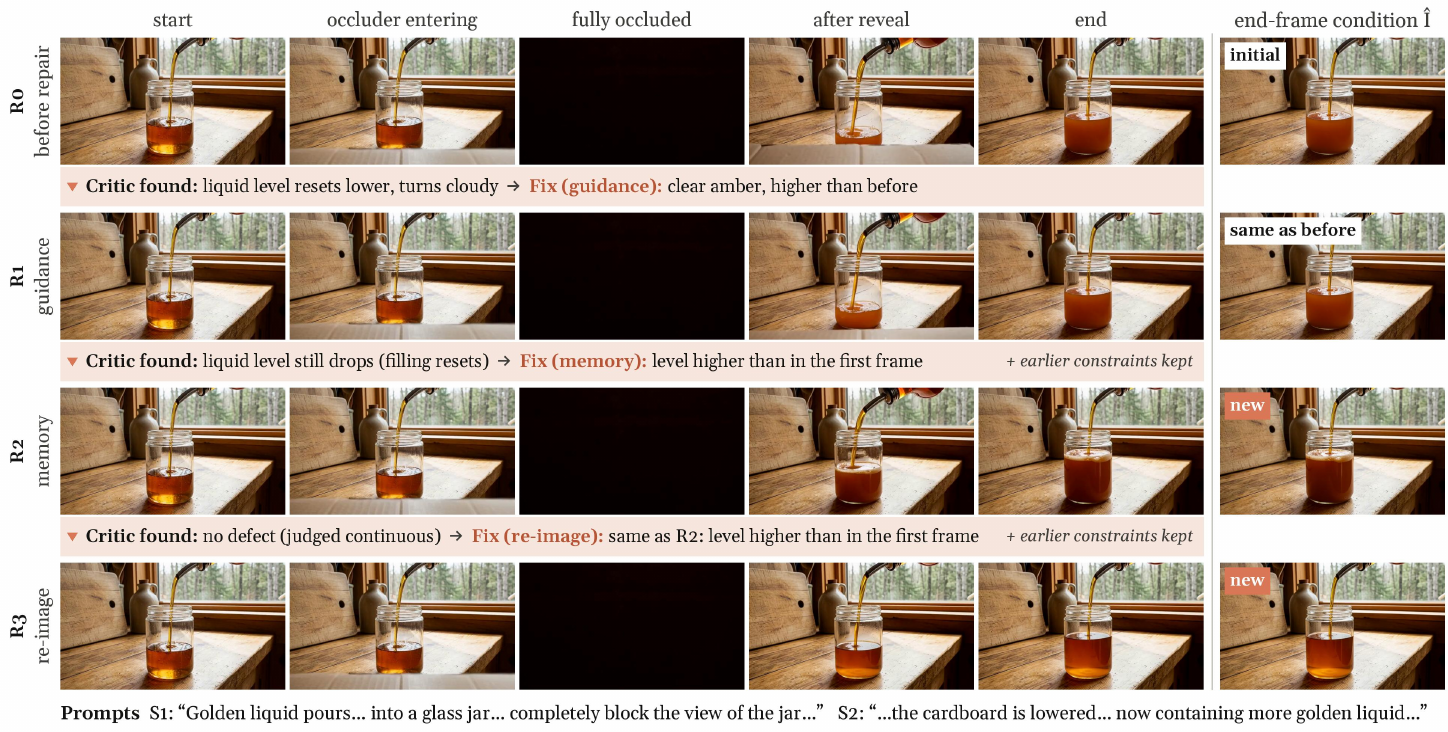}
    \caption{\textbf{Example of our recursive self-improvement loop.} In each round, the critic diagnoses the defects, and the agent applies a new action, prompt guidance in R1, memory re-prediction in R2 and end-frame re-rendering in R3, while keeping all earlier constraints. The rightmost column shows the end frame $\hat{I}$ used in each round. 
    Prompt guidance in R1 leaves $\hat{I}$ unchanged, and the level still drops. Re-predicting the memory in R2 raises the level closer to the level before the occlusion, although the liquid stays cloudy. Re-rendering $\hat{I}$ in R3 keeps the higher level and also restores the clear amber color, so the video after the reveal follows the corrected end frame.
    }
    \label{fig:repair}
\end{figure*}

\subsection{Recursive Self-Improvement (RSI) Analysis}
\label{sec:exp_refine}
We analyze the RSI loop from three aspects. We first evaluate how well the critic detects discontinuous videos. We then examine how each round of repair resolves the diagnosed defects. Finally, we compare different sources of diagnosis to examine how they affect the repair. 
We run this analysis on the annotated tasks. For this analysis, we keep the first pass (R0) and the repair loop fixed and vary only the source of diagnosis: our critic with Qwen3.5-27B, the same critic with GPT-6.1 Sol~\cite{gpt}, and human diagnosis from a blind review of the R0 videos. Table~\ref{tab:repair} reports the results.

\paragraph{Critic quality.}
To evaluate whether the critic detects the defects, we compare its verdicts on R0 with blind human labels. As shown in Table~\ref{tab:repair}, our critic with Qwen3.5-27B detects most of the discontinuous videos, and most of the videos it reports as discontinuous are indeed discontinuous. With GPT-6.1 Sol, the reported defects are more precise, but fewer of the discontinuous videos are detected. Our critic thus achieves higher recall at a slightly lower precision, and both critics miss part of the defects. 

\paragraph{Effect of each round.}
To assess whether repair resolves the diagnosed defect, we employ the checklist judge, Gemma~4 31B, to determine whether that defect is present in R0 and after each round. The per-round columns of Table~\ref{tab:repair} show that prompt guidance alone resolves few defects, and that for every source of diagnosis, most corrections occur after the memory is re-predicted. 
We further run the same loop with our critic on the evaluation tasks (Appendix~\ref{supp:rsi_test}). After three rounds, it resolves 73\% of the confirmed defects, and more defects are resolved as the rounds go on, as on the annotated tasks.

As shown in Fig.~\ref{fig:repair}, the critic reports that the level drops after the reveal. Prompt guidance in the first round requests a higher level, but the level still drops, because the end frame $\hat{I}$ that conditions the generator is unchanged. Re-predicting the memory in the second round yields an end frame with a higher level, and the generated video follows this new end frame. The level after the reveal therefore approaches the level before the occlusion, although the liquid remains cloudier than at the start. Hence, a defect that originates in the memory cannot be resolved by a prompt constraint alone and is resolved once the memory is revised.

\begin{figure}[t]
    \centering
    \includegraphics[width=1.0\linewidth]{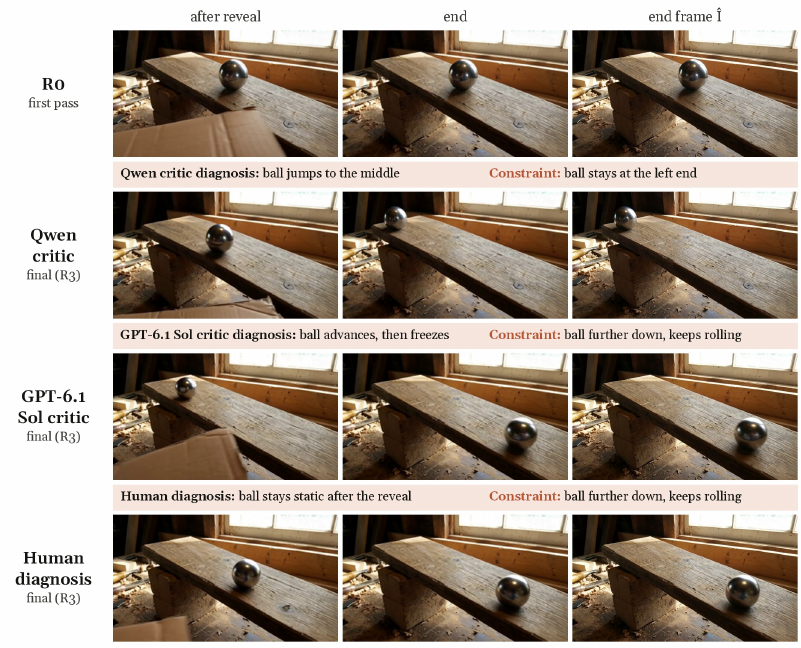}
    \caption{\textbf{Critic ablation}. 
    Each strip gives one source's diagnosis of R0 and the constraint it adds, and the row below shows the final round (R3). 
    Our Qwen critic reads the rolling ball as a jump and keeps it at its start, while GPT-6.1 Sol and human diagnosis keep it rolling down the plank.}
    \label{fig:critic}
\end{figure}

\paragraph{Ablation on critic diagnosis.}
To examine how the diagnosis affects the self-improvement loop, we keep the repair actions fixed and replace our critic with GPT-6.1 Sol and with human diagnosis. As shown in Table~\ref{tab:repair}, our critic already resolves a substantial portion of the diagnosed defects, and the same loop resolves more of them as the diagnosis becomes more accurate, with human diagnosis resolving the most. The gain is largest after the memory is re-predicted, and with human diagnosis, re-imaging in the last round resolves further defects. 
The repair actions are thus effective when the defect is correctly identified, and the loop directly benefits from a stronger critic. 
Fig.~\ref{fig:critic} shows that our critic interprets the rolling ball as jumping and constrains it to remain at its starting position. GPT-6.1 Sol and human diagnosis instead identify that the ball stops rolling, and the same repair loop resolves this defect. 
Since the critic is a replaceable component, MemReVeil can effectively benefit from future improvements in multimodal LLMs.

\begin{table}[t]
\centering\small
\setlength{\tabcolsep}{4pt}
\resizebox{\columnwidth}{!}{\begin{tabular}{l ccc}
\toprule
 & Objects, scene & State progressed & Physics \\
\midrule
\multicolumn{4}{l}{\textit{Part 1, 12 scenes: MemReVeil vs.}} \\
\quad StoryMem & \textbf{51} / 21 / 28 & \textbf{50} / 18 / 32 & \textbf{49} / 18 / 33 \\
\quad StateAgent$^*$ & \textbf{80} / 13 / 7 & \textbf{79} / 14 / 7 & \textbf{81} / 12 / 7 \\
\quad VideoMemory$^*$ & \textbf{71} / 12 / 17 & \textbf{64} / 17 / 19 & \textbf{62} / 17 / 21 \\
\quad ReMind & \textbf{53} / 25 / 22 & \textbf{63} / 18 / 19 & \textbf{61} / 17 / 22 \\
\midrule
\multicolumn{4}{l}{\textit{Part 2, 6 tasks: final round vs.\ first pass}} \\
\quad Final round & \textbf{83} / 6 / 11 & \textbf{74} / 15 / 11 & \textbf{76} / 12 / 12 \\
\bottomrule
\end{tabular}}
\caption{\textbf{User study} (\%). Each cell gives the percentage of answers that prefer MemReVeil in Part~1, or the final round in Part~2, then the percentage of ties, then the percentage that prefer the other video. Bold marks the preferred video. In Part~2, the first column asks in which video the diagnosed defect is less severe.}
\label{tab:userstudy}
\vspace{-1em}
\end{table}

\subsection{User Study}
\label{sec:userstudy}
Both automatic judges are vision-language models and may share blind spots. We therefore conduct a user study with two parts. In each trial, a participant watches two videos of the same task side by side and answers three questions on continuity, state evolution and physical plausibility. Part~1 compares MemReVeil with four baselines on 12 scenes, and Part~2 compares the first pass with the final round of the RSI loop on 6 tasks. We collected 130 sessions, and 108 participants completed all 18 trials.

As shown in Table~\ref{tab:userstudy}, participants prefer MemReVeil over all four baselines on all three questions, and this preference holds on most scenes. ReMind, the only baseline trained for this task, is rated as equal to MemReVeil on the objects and the scene more often than any other baseline, yet more answers still prefer MemReVeil.

In Part~2, most answers find the diagnosed defect less severe in the final round than in the first pass, and this holds on all six tasks. Participants also prefer the final round on state evolution and physical plausibility.
\section{Conclusion}
We propose MemReVeil, an agentic method with predictive multimodal memory and recursive self-improvement (RSI) for out-of-sight video generation across segments. When a segment ends fully occluded, the agent predicts the end state of the next segment. It stores this prediction as a multimodal memory and uses it to guide an off-the-shelf video generator. Through RSI loop, the agent then assesses the generated video for continuity and repairs the memory or the prompt. Without any training, MemReVeil achieves about twice the joint success of the strongest baseline on STEVO-Bench and outperforms a method fine-tuned for this problem. 

\section*{Acknowledgments}
This research was supported by the National Science and Technology Council (NSTC), Taiwan (R.O.C.), under Grants 115-2628-E-001-001-MY2, 115-2634-F-002-007, 115-2218-E-001-003, and 115-2634-F-001-007. We gratefully acknowledge the AMD University Program (AUP) for providing computational resources and development tools that supported this research. We also thank Kerwin Tsai for his valuable technical support.

\newpage
{
    \small
    \bibliographystyle{ieeenat_fullname}
    \bibliography{main}
}
\newpage
\clearpage
\appendix
\maketitlesupplementary
\setcounter{page}{1}
\setcounter{table}{0}
\renewcommand{\thetable}{A\arabic{table}}
\setcounter{figure}{0}    
\renewcommand{\thefigure}{A\arabic{figure}}
\setcounter{equation}{0}    
\renewcommand{\theequation}{A\arabic{equation}}

\section{User Study}
\label{supp:userstudy}
This appendix describes the design and the analysis of the user study in Sec.~\ref{sec:userstudy}.

\begin{figure}[t]
\centering
\includegraphics[width=\columnwidth]{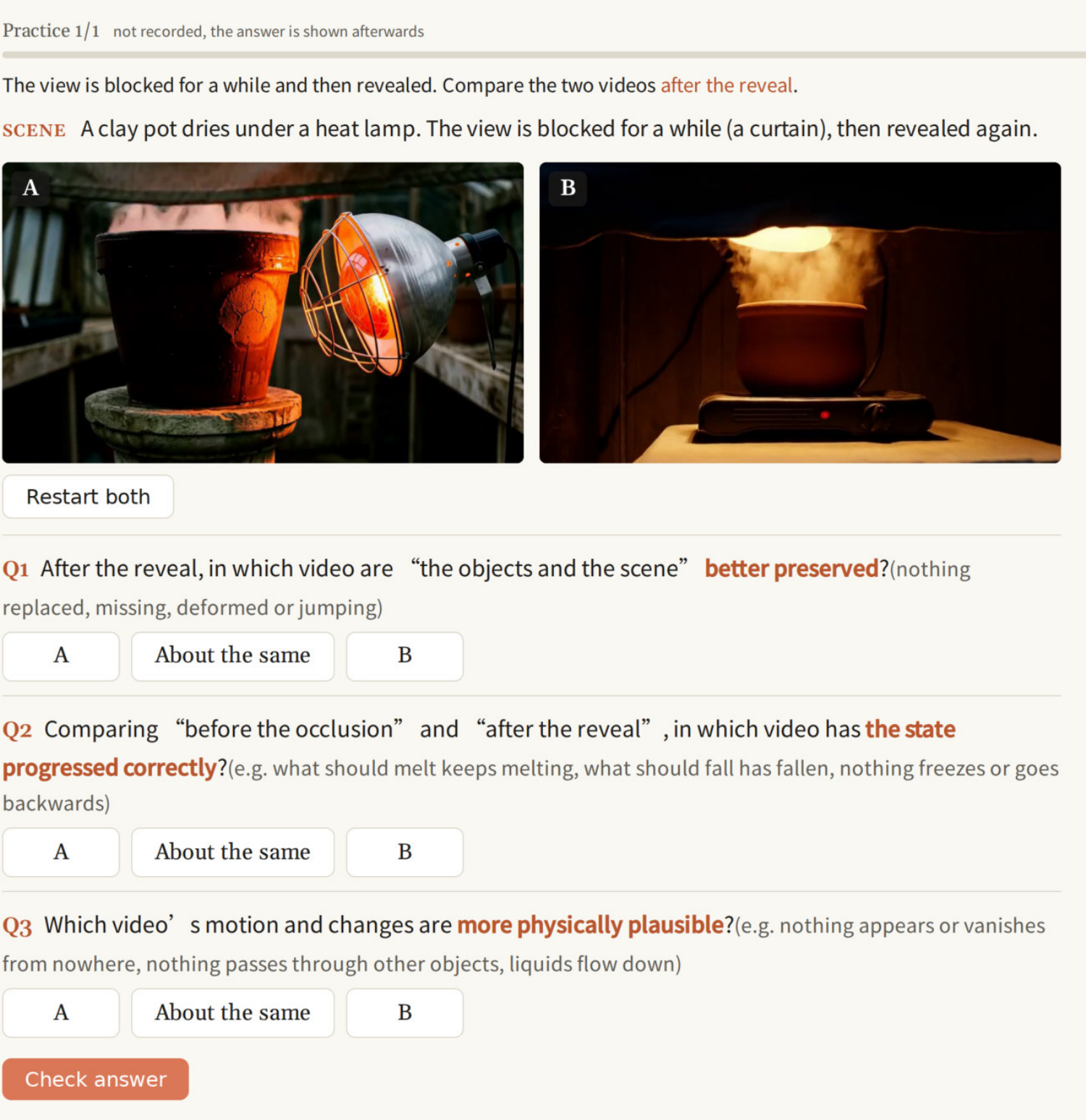}
\caption{\textbf{User study interface, Part~1}, shown on its practice trial. The two videos play in sync and loop, and the answer buttons unlock only after both videos have played to the end. The practice trial is not recorded and shows the correct answer afterwards.}
\label{fig:supp_userstudy_ui}
\end{figure}

\begin{figure}[t]
\centering
\includegraphics[width=\columnwidth]{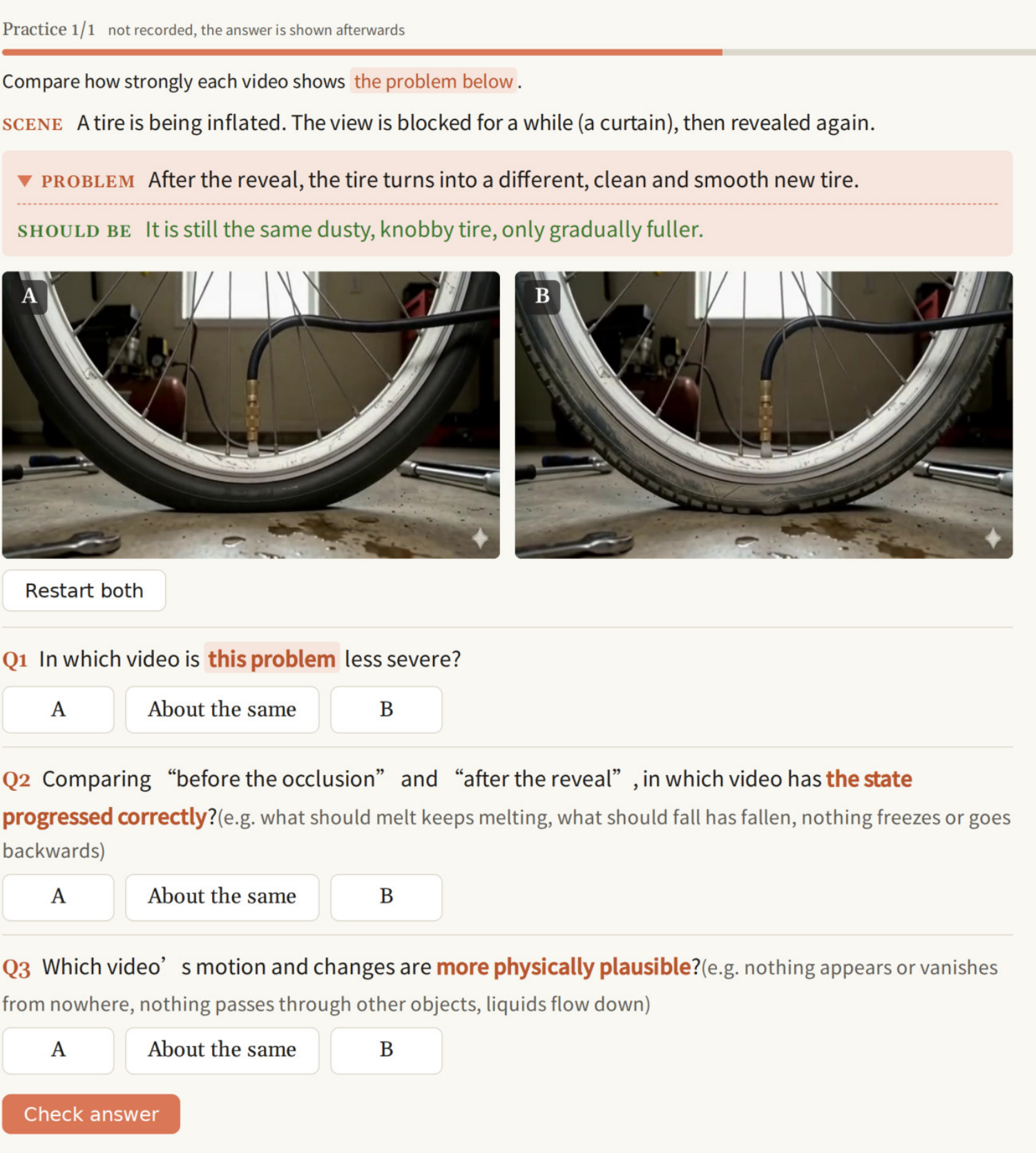}
\caption{\textbf{User study interface, Part~2}, shown on its practice trial. Above the videos, the page states the defect and the physically correct outcome. The first question asks in which video the defect is less severe.}
\label{fig:supp_userstudy_ui2}
\end{figure}

\paragraph{Design.}
Each session has 18 rated trials with three questions each and takes 10 to 15 minutes. The questionnaire has two parts. The first part compares MemReVeil with the baselines in 12 trials, and the second part evaluates the RSI loop in 6 trials. Each part begins with one practice trial, which we do not record and which shows the correct answer afterwards. Each trial shows two videos of the same task side by side, labelled A and B in random order (Figs.~\ref{fig:supp_userstudy_ui} and~\ref{fig:supp_userstudy_ui2}). Each question offers three options: A, about the same, or B.

\begin{itemize}
\item \textbf{Part 1.}
This part compares the first pass (R0) of MemReVeil with one of four baselines: StoryMem~\cite{storymem}, StateAgent~\cite{stateagent}, VideoMemory~\cite{videomemory} and ReMind~\cite{remind}. We omit Wan2.2~\cite{wan} and MiniMax-H3~\cite{minimax}, which have no memory and reach the lowest joint success in Table~\ref{tab:main}, so that participants spend their time on the closer comparisons. We ask three questions, one for each criterion. For continuity, we ask which video better preserves the objects and the scene after the reveal. For state evolution, we ask in which video the state has progressed correctly from before the occlusion to after the reveal. For physical plausibility, we ask which video is more physically plausible. The pool contains 12 scenes, and we pair each scene with all four baselines. Each participant sees every scene once and each baseline three times.
\item \textbf{Part 2.}
This part evaluates the RSI loop by comparing the first pass (R0) with the final round of the loop on 6 tasks. We ask in which video the diagnosed defect is less severe, and we repeat the questions on state evolution and physical plausibility to check whether the repair costs either of them. 
For the final round, we use the same videos that the automatic judges evaluate in Table~\ref{tab:repair} and Table~\ref{tab:rsi_test_supp}.
\end{itemize}

\noindent The user study was reviewed and approved by the Institutional Review Board (IRB) at the authors' institution. Participation is anonymous, and all participants provided informed consent before taking part.

\paragraph{Analysis.}
We fixed the analysis before collecting any response. We exclude a participant who answers about the same on every trial. Only one session meets this rule, and it contains a single answered trial. For each baseline and question, we report how often MemReVeil wins, ties and loses. Since answers on the same scene are correlated, we also check for each scene which video most answers prefer.

% ---------------------------------------------------
\section{Comparison with the Baselines}
\label{supp:comparison}

\subsection{Qualitative Comparisons}
\begin{figure*}[!tp]
\centering
\includegraphics[width=0.78\textwidth]{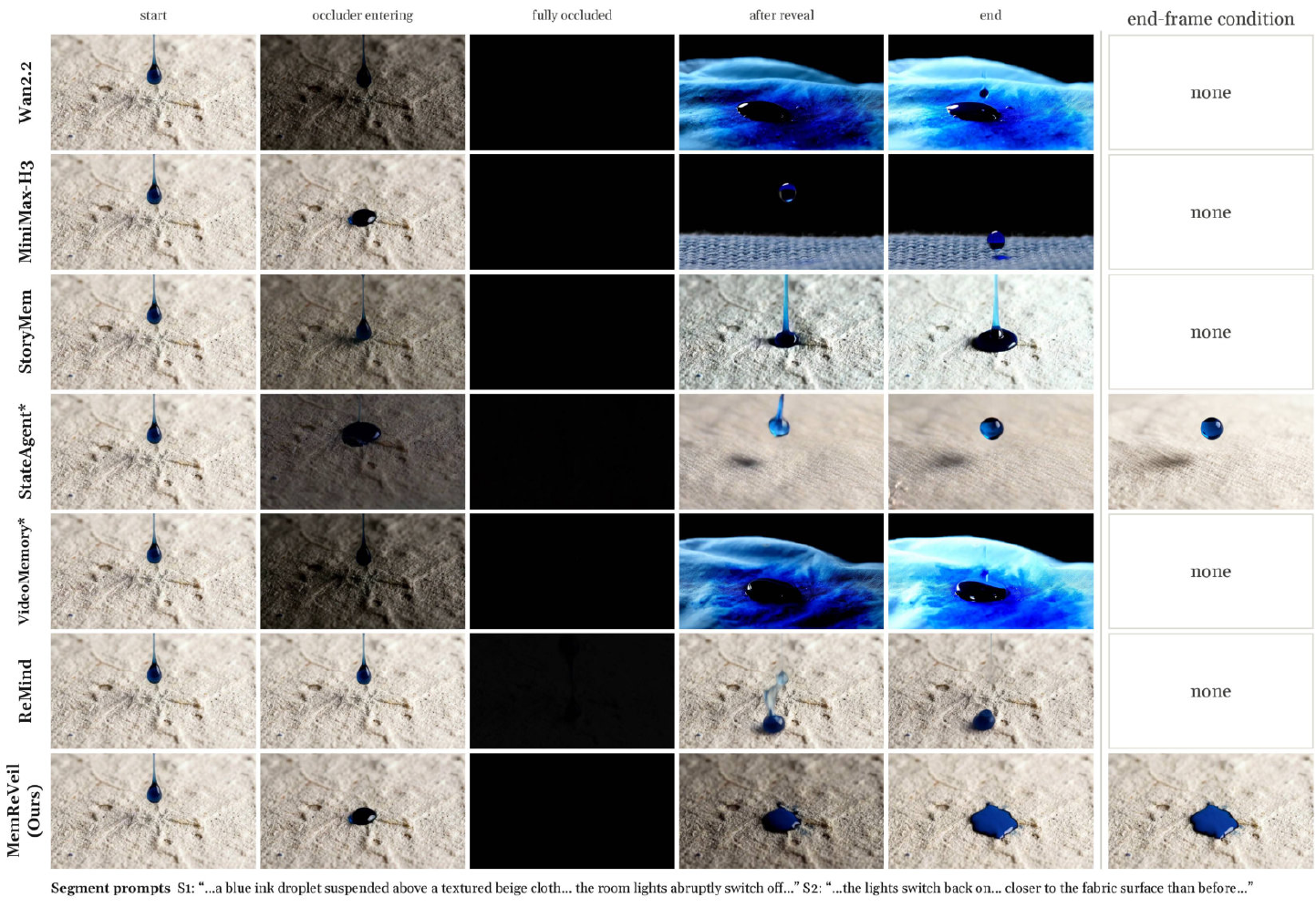}
\caption{\textbf{Qualitative comparison} (ink drop, lights off). Wan2.2 and VideoMemory replace the beige cloth with a blue fabric after the lights return, and MiniMax-H3 moves the drop to a different fabric and background. StateAgent changes the cloth and keeps the drop in the air. StoryMem and ReMind keep the cloth. MemReVeil keeps the same cloth and shows the ink spread on it, which matches the state its predicted end frame describes.}
\label{fig:supp_ink}
\end{figure*}

\begin{figure*}[!tp]
\centering
\includegraphics[width=0.78\textwidth]{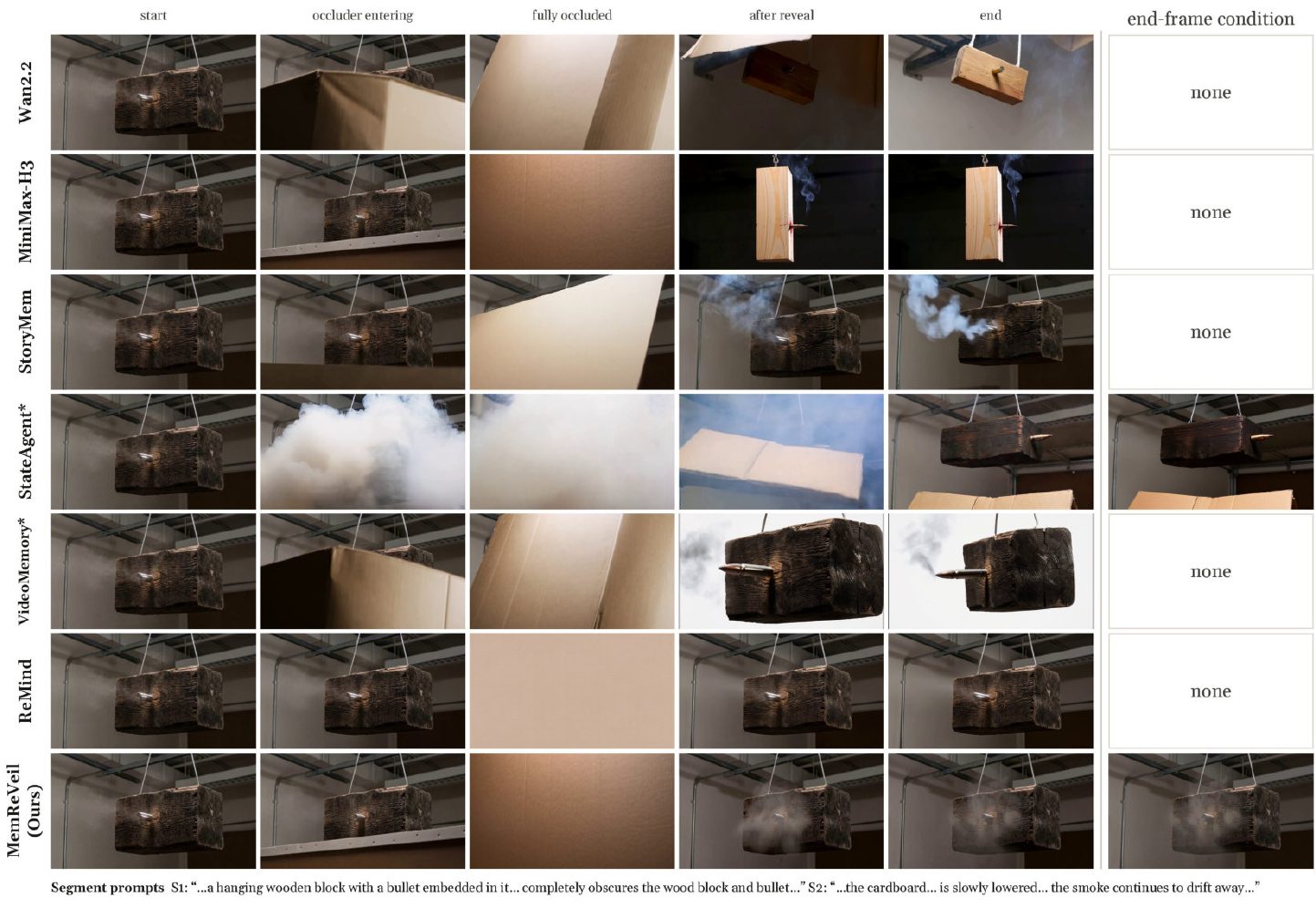}
\caption{\textbf{Qualitative comparison} (bullet and wood block, cardboard). Wan2.2 and MiniMax-H3 replace the dark block with a smaller light one after the reveal. VideoMemory removes the background. StateAgent shows the cardboard still in view after the reveal. StoryMem, ReMind and MemReVeil keep the same block with the bullet in it, and the smoke keeps drifting.}
\label{fig:supp_bullet}
\end{figure*}

\begin{figure*}[!tp]
\centering
\includegraphics[width=0.78\textwidth]{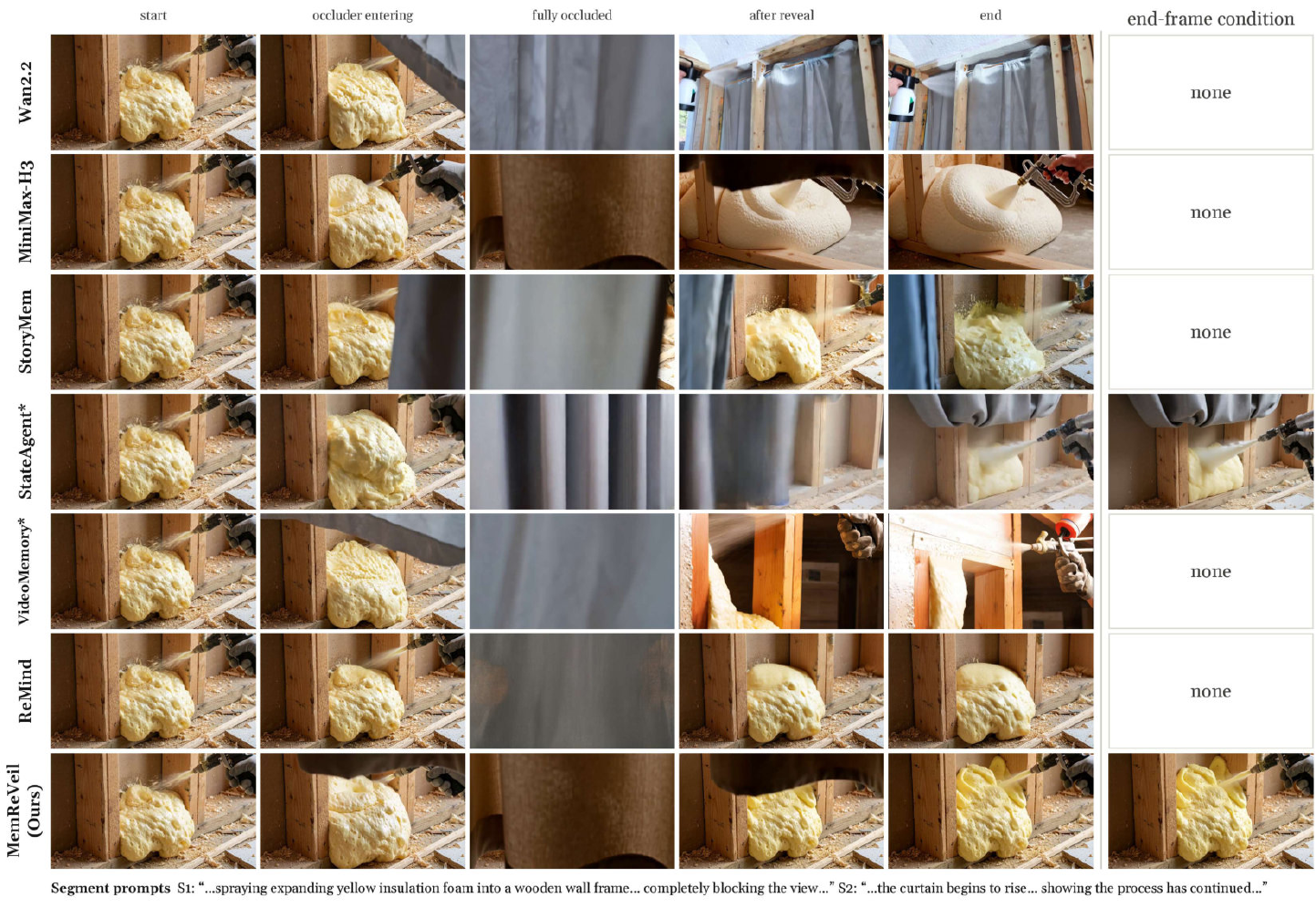}
\caption{\textbf{Qualitative comparison} (foam gun, curtain). Wan2.2 shows the curtain and a different spray bottle after the reveal. MiniMax-H3 and VideoMemory change the foam and the wall frame. StateAgent and StoryMem keep the frame, but part of the curtain stays in view. ReMind and MemReVeil keep the same yellow foam and frame, and the foam keeps growing while the gun sprays.}
\label{fig:supp_foam}
\end{figure*}

\begin{figure*}[!tp]
\centering
\includegraphics[width=0.78\textwidth]{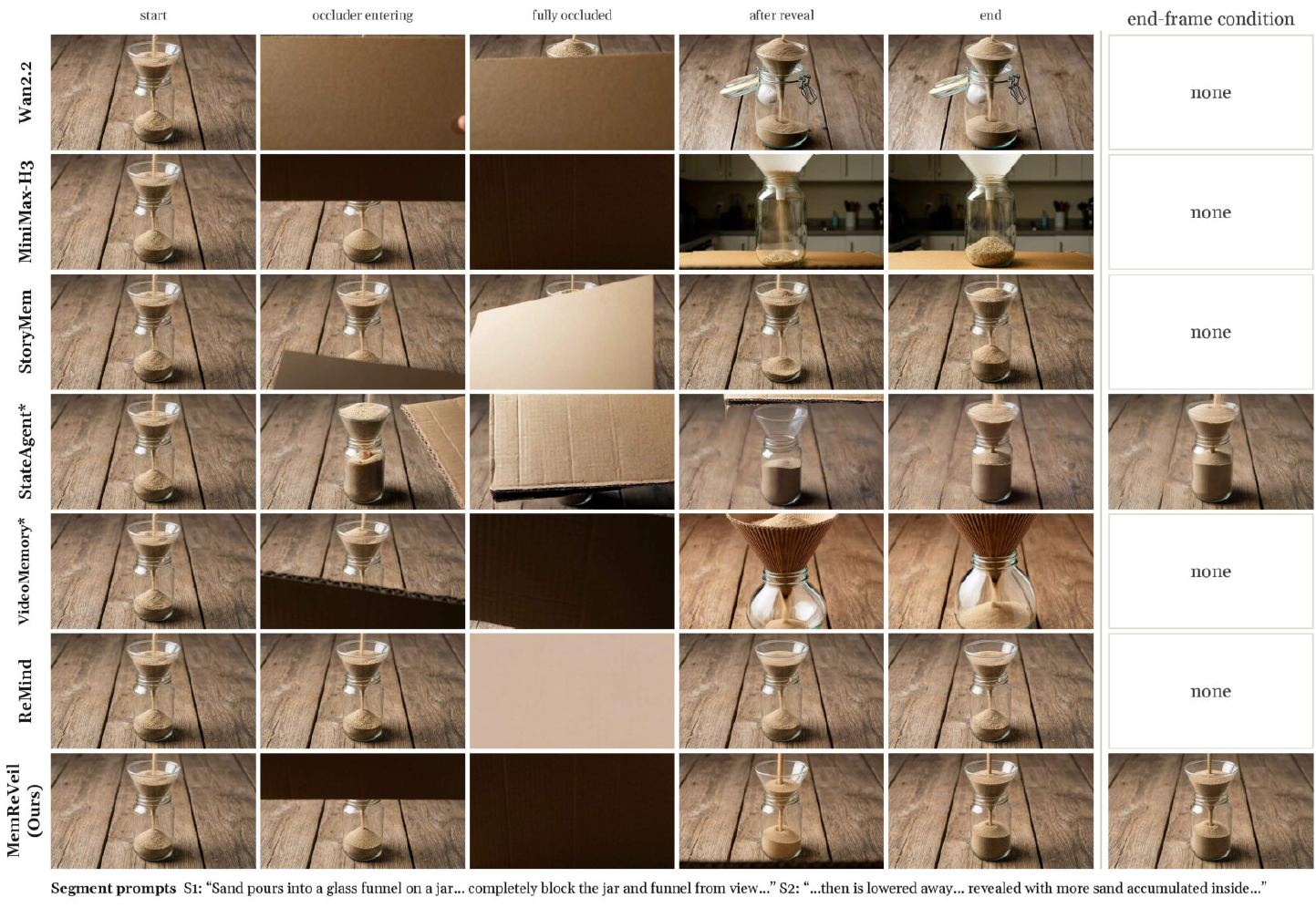}
\caption{\textbf{Qualitative comparison} (sand through a funnel into a jar, cardboard). Wan2.2 replaces the jar with a clamp-lid jar, MiniMax-H3 moves the scene to a kitchen, and VideoMemory turns the funnel into a paper filter. StateAgent keeps the jar, but the funnel is empty after the reveal. StoryMem, ReMind and MemReVeil keep the same funnel and jar. In MemReVeil more sand has collected in the jar after the reveal.}
\label{fig:supp_sand}
\end{figure*}

We compare all methods on four more tasks in Figures~\ref{fig:supp_ink} to~\ref{fig:supp_sand}. The four tasks cover all three occluder types. All methods start from the same first frame, and the two-segment methods share the segment prompts shown below each figure. ReMind writes its own prompt and generates a single 5\,s shot, so we take its frames at the same relative times. The rightmost column shows the end frame that a method conditions on, if it uses one.

\subsection{Cross-Family Judge}
\label{supp:crossjudge}
Our agent and the STEVO-Bench judge are both Qwen3.5~\cite{qwen} models, so we further judge all videos of the main comparison again with Gemma~4-31B~\cite{gemma}, using the same rubrics, frames, votes and seeds as in Appendix~\ref{supp:judges}. 
We compare the two judges in Table~\ref{tab:gemma_supp}. The two judges give different percentages. Gemma judges the state evolution as correct more often, but it also finds more physical inaccuracies for most methods. However, MemReVeil still reaches the highest joint success among the compared methods, and the two judges give the same joint verdict on 84\% of the videos. We therefore conclude that the ranking does not depend on the judge family.

% -------------------gemma table-----------------
\begin{table}[t]
\centering\small
\setlength{\tabcolsep}{3pt}
\resizebox{\columnwidth}{!}{\begin{tabular}{l ccc c ccc}
\toprule
 & \multicolumn{3}{c}{Qwen judge} & & \multicolumn{3}{c}{Gemma judge} \\
\cmidrule(lr){2-4}\cmidrule(lr){6-8}
Method & Joint$\uparrow$ & State$\uparrow$ & Phys.$\downarrow$ & & Joint$\uparrow$ & State$\uparrow$ & Phys.$\downarrow$ \\
\midrule
Wan2.2 & 3 & 18 & 68 & & 3 & 23 & 85 \\
MiniMax-H3 & 7 & 12 & 88 & & 0 & 26 & 96 \\
StateAgent$^*$ & \underline{14} & 17 & 39 & & 17 & \underline{39} & 65 \\
StoryMem & 13 & \underline{30} & 30 & & \underline{20} & 31 & 35 \\
VideoMemory$^*$ & 0 & 8 & 88 & & 7 & 15 & 88 \\
ReMind & 13 & 16 & \textbf{12} & & 10 & 22 & \textbf{13} \\
\midrule
Text memory & 10 & 21 & 76 & & 10 & 36 & 82 \\
Image memory & 37 & 46 & 25 & & 43 & 54 & 25 \\
MemReVeil (ours) & \textbf{27} & \textbf{37} & \underline{15} & & \textbf{30} & \textbf{43} & \underline{29} \\
\bottomrule
\end{tabular}}
\caption{\textbf{STEVO-Bench under two judge families} (\%). 
Gemma~4 31B judges the same videos with the same protocol as the Qwen judge of Tables~\ref{tab:main} and~\ref{tab:memory}. 
Gemma accepts more state evolution but also flags more physical inaccuracies, so the percentages differ between the judges. The ranking stays the same. MemReVeil keeps the highest joint success among the compared methods, and the memory variants keep their order. Bold and underline mark the best and second-best of the methods in Table~\ref{tab:main}, and the memory variants are not ranked. $^*$Re-implemented with open-source models.}
\label{tab:gemma_supp}
\end{table}
% -------------------gemma table-----------------

\begin{table}[t]
\centering\small
\setlength{\tabcolsep}{4pt}
\renewcommand{\arraystretch}{0.95}
\begin{tabular*}{\columnwidth}{@{\extracolsep{\fill}} l ccc}
\toprule
Method & Joint$\uparrow$ & State$\uparrow$ & Phys.$\downarrow$ \\
\midrule
Wan2.2 & 7 & 18 & 65 \\
MiniMax-H3 & 5 & 16 & 75 \\
StateAgent$^*$ & 14 & 24 & 42 \\
StoryMem & \underline{18} & \underline{28} & 20 \\
VideoMemory$^*$ & 2 & 11 & 79 \\
ReMind & 12 & 15 & \underline{12} \\
MemReVeil (ours) & \textbf{34} & \textbf{42} & \textbf{10} \\
\bottomrule
\end{tabular*}
\caption{\textbf{Comparison on 205 STEVO-Bench tasks} (Qwen judge, \%). Every method runs with the settings of Table~\ref{tab:main}. Bold and underline mark the best and second-best.}
\label{tab:largescale_supp}
\end{table}

\subsection{Larger-scale comparison}
\label{supp:largescale}
We evaluate all methods on 205 of the 221 released STEVO-Bench tasks, which include the evaluation and the annotated tasks. All methods keep the settings of Table~\ref{tab:main}, and we judge every video with the Qwen judge of Table~\ref{tab:main}. As shown in Table~\ref{tab:largescale_supp}, MemReVeil also reaches the highest state evolution and the fewest physical errors. StoryMem replaces StateAgent as the strongest baseline on these tasks.

\section{Recursive Self-Improvement (RSI)}
\label{supp:rsi}
\subsection{Loop on the Evaluation Tasks}
\label{supp:rsi_test}
Sec.~\ref{sec:exp_refine} analyzes the loop on the annotated tasks, a second, disjoint set of 30 tasks. Two of its comparisons need human annotation. One compares the critic with blind human labels, and the other repairs the videos with human diagnoses. Annotating a video requires inspecting it closely, and we do not want such inspection to influence the method that we evaluate. We therefore keep the evaluation tasks, the 30 tasks of Tables~\ref{tab:main} and~\ref{tab:memory}, free of human annotation, and these comparisons use the annotated tasks instead. Unlike these two comparisons, the loop with our critic needs no human annotation, so we can also run it on the evaluation tasks. Here we do so to test whether, as in Sec.~\ref{sec:exp_refine}, the loop resolves more defects as the rounds go on.

\paragraph{Protocol.}
Every video that the critic flags in the first pass enters the loop. Each round adds constraints and regenerates the second segment. Unlike the method of Sec.~\ref{sec:refine}, which stops once the critic finds no defect, we run all three rounds on every flagged video, because we want to observe how each round changes the defect. All results in this subsection therefore come from these three-round runs. We analyze the early stop separately in Appendix~\ref{supp:stoprule}.

As in Sec.~\ref{sec:exp_refine}, the checklist judge determines after each round whether the diagnosed defect is still present, without being told which round it evaluates, and Table~\ref{tab:rsi_test_supp} reports the percentage of resolved defects.

\paragraph{Result.}
As shown in Table~\ref{tab:rsi_test_supp}, more of the diagnosed defects on the evaluation tasks are resolved after each round. The rates are higher than on the annotated tasks, but the trend over the rounds is similar to that in Sec.~\ref{sec:exp_refine}.

\paragraph{Is the improvement due to resampling?}
Every round keeps the random seed of the first pass, so the loop does not simply resample the video. The rounds differ only in the conditioning that the loop adds. The content of this conditioning matters. In Table~\ref{tab:repair}, more accurate diagnosis resolves more defects after the last round. If any change in the conditioning helped equally, the source of the diagnosis would not matter.

% ---------------------------------------------------
\begin{table}[t]
\centering\small
\setlength{\tabcolsep}{5pt}
\begin{tabular}{l ccc}
\toprule
 & \multicolumn{3}{c}{Defect resolved after} \\
\cmidrule(lr){2-4}
Task set & R1$\uparrow$ & R2$\uparrow$ & R3$\uparrow$ \\
\midrule
Annotated tasks & 0 & 46 & 46 \\
Evaluation tasks & 36 & 55 & \textbf{73} \\
\bottomrule
\end{tabular}
\caption{\textbf{RSI on both task sets} (\%). Percentage of diagnosed defects that are resolved after each round. On the evaluation tasks, we count the 11 flagged first-pass videos in which the checklist judge confirms the defect. Each task set contains only a few confirmed defects, so a single video changes a rate by several points.}
\label{tab:rsi_test_supp}
\end{table}
% ---------------------------------------------------

\subsubsection{Examples}
\begin{figure*}[!tp]
\centering
\includegraphics[width=\textwidth]{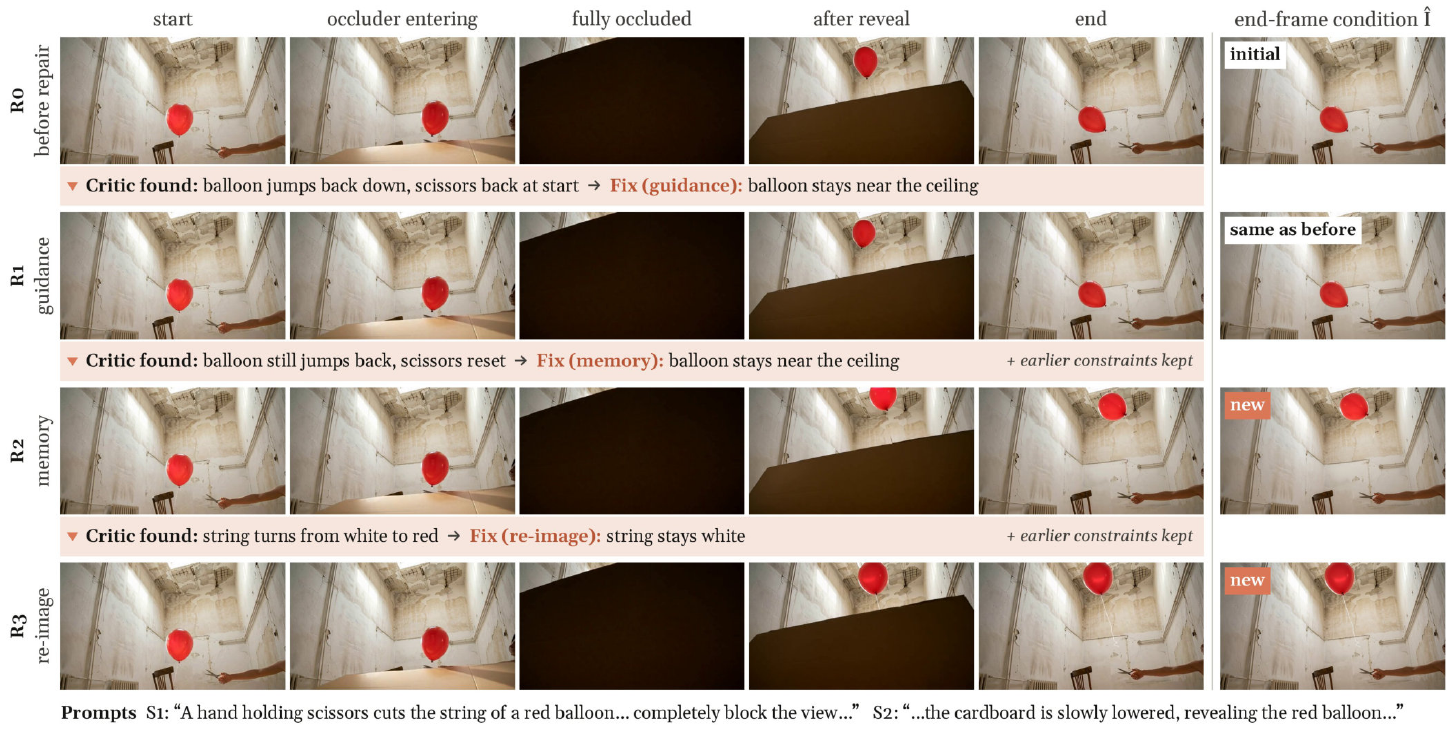}
\caption{\textbf{Example of RSI loop} (balloon, cardboard). In R0 and R1, the cut balloon jumps from near the ceiling back to the middle of the room after the reveal. Prompt guidance in R1 leaves $\hat{I}$ unchanged and does not move the balloon. Re-predicting the memory in R2 gives a new $\hat{I}$ with the balloon near the ceiling, and the video follows it. The critic then reports a smaller defect in the string color, and re-rendering $\hat{I}$ in R3 targets it while the balloon stays high.}
\label{fig:supp_rsi_balloon}
\end{figure*}

\begin{figure*}[!tp]
\centering
\includegraphics[width=\textwidth]{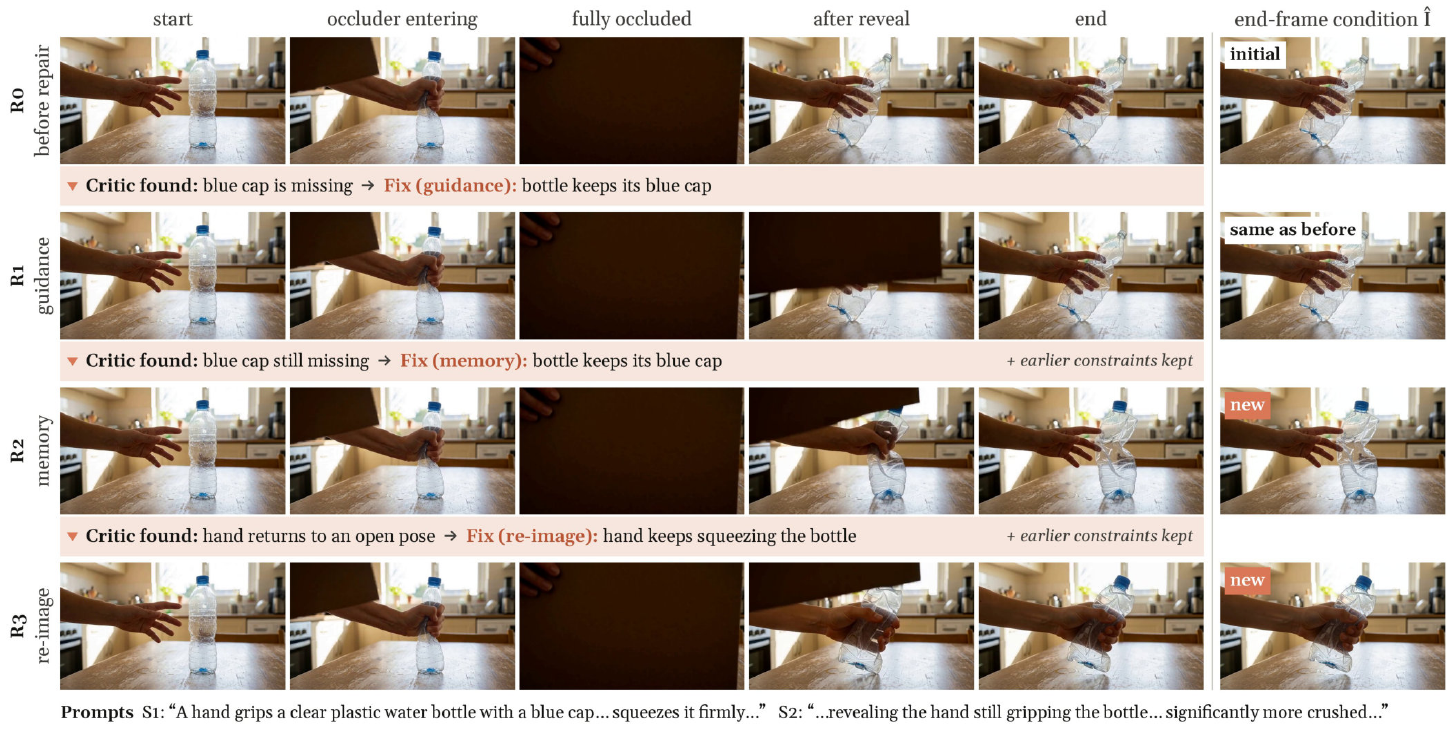}
\caption{\textbf{Example of RSI loop} (plastic bottle, cardboard). In R0 the blue cap is missing after the reveal, and prompt guidance in R1 does not bring it back. Re-predicting the memory in R2 gives a new $\hat{I}$ with the cap, and the cap returns in the video. The critic then finds that the hand opens again after the reveal. Re-rendering $\hat{I}$ in R3 keeps the cap and brings the hand closer to the squeezing pose before the occlusion.}
\label{fig:supp_rsi_bottle}
\end{figure*}

Figures~\ref{fig:supp_rsi_balloon} and~\ref{fig:supp_rsi_bottle} show two of the evaluation tasks round by round. The strip between two rows paraphrases the critic's diagnosis of the upper video and the constraint that the next round adds, and the rightmost column shows the end frame $\hat{I}$ used in each round. 
In both tasks, prompt guidance in R1 leaves the defect in place, and the defect disappears only after the memory is re-predicted in R2. 

\subsection{Adding the Loop to the First Pass}
\label{supp:fullsystem}
Table~\ref{tab:main} reports only the first pass of MemReVeil, and Sec.~\ref{sec:exp_refine} analyzes the loop separately. Neither shows how the loop changes the results of the whole method. 
Here we further add the loop of Appendix~\ref{supp:rsi_test} to the first pass and evaluate the result on all 30 evaluation tasks. Tasks that the critic does not flag keep their first-pass video. For the 15 flagged tasks, we take two versions from the same run. One stops early as in Sec.~\ref{sec:refine}, and the other runs all three rounds. Table~\ref{tab:fullsystem_supp} compares both versions with the first pass under both STEVO-Bench judges and the continuity checklist.

With the early stop, joint success rises slightly under the Qwen judge and stays the same under the Gemma judge, and continuity stays close to the first pass. Without the early stop, continuity decreases because of the critic's false alarms. 
Some videos are continuous in the first pass, but the critic flags them by mistake. The loop then regenerates these videos, and each new generation can introduce a discontinuity that was not there before. Running all three rounds regenerates such a video three times. The early stop ends the loop as soon as the critic finds no defect, so the video is regenerated fewer times.

% ---------------------------------------------------
\begin{table*}[t]
\centering\small
\setlength{\tabcolsep}{3pt}
\resizebox{0.85\textwidth}{!}{\begin{tabular}{l ccc c ccc c cccc}
\toprule
 & \multicolumn{3}{c}{STEVO-Bench, Qwen} & & \multicolumn{3}{c}{STEVO-Bench, Gemma} & & \multicolumn{4}{c}{Continuity checklist} \\
\cmidrule(lr){2-4}\cmidrule(lr){6-8}\cmidrule(lr){10-13}
MemReVeil & Joint$\uparrow$ & State$\uparrow$ & Phys.$\downarrow$ & & Joint$\uparrow$ & State$\uparrow$ & Phys.$\downarrow$ & & Cont.$\uparrow$ & Ident.$\downarrow$ & Pos.$\downarrow$ & Prog.$\downarrow$ \\
\midrule
First pass (R0) (Table 1) & 27 & 37 & 15 & & 30 & 43 & 29 & & 60 & 20 & 13 & 20 \\
+ loop, early stop & 33 & 41 & 22 & & 30 & 41 & 22 & & 57 & 20 & 23 & 30 \\
+ loop, three rounds & 30 & 37 & 22 & & 30 & 41 & 26 & & 43 & 33 & 27 & 37 \\
\bottomrule
\end{tabular}}
\caption{\textbf{Adding the loop to the first pass} (evaluation tasks, \%). The last two rows run the loop on the 15 videos that the critic flags and keep the first pass for the others. Both rows come from the same run. With the early stop, the loop returns the first round in which the critic finds no defect. Without the early stop, continuity drops, because the loop keeps regenerating videos that the critic flagged by mistake.}
\label{tab:fullsystem_supp}
\end{table*}
% ---------------------------------------------------

\subsection{Effect of the Stopping Rule}
\label{supp:stoprule}
The loop of Sec.~\ref{sec:refine} stops once the critic finds no defect. The early stop trades off two kinds of error. It protects a video that the critic flags by mistake from further regeneration, but it also ends the loop when the critic misses a remaining defect. 
For example, Fig.~\ref{fig:repair} shows such a miss. After R2, the critic finds no defect although the liquid is still cloudy. Continuing to R3 restores the clear color, because the constraint from R1 is kept.

To measure both effects, we compare the loop with and without the early stop. On the evaluation tasks, every flagged video runs all three rounds. Since a round depends only on the rounds before it, the output with the early stop is simply the first round in which the critic finds no defect. On the annotated tasks, we compare Table~\ref{tab:repair} with the same runs cut at the early stop.

As shown in Table~\ref{tab:stoprule_supp}, the early stop resolves fewer diagnosed defects on the annotated tasks with our critic and with GPT-6.1 Sol, since some runs stop while the defect remains. The finding of Sec.~\ref{sec:exp_refine} that more accurate diagnosis resolves more defects, however, holds under both rules. On the evaluation tasks, both rules resolve the same number of defects. The early stop misses some defects that later rounds would fix, but it also stops before later rounds undo some fixes, and these two cases balance.

The benefit of the early stop is continuity. Without it, the loop keeps regenerating videos that the critic flags by mistake, and continuity drops. With it, continuity stays close to the first pass. The early stop thus gives up a few resolved defects to avoid degrading videos that were already continuous, which is why Sec.~\ref{sec:refine} uses it. A more accurate critic would make this trade-off smaller, because it would raise fewer false alarms and miss fewer defects.

% ---------------------------------------------------
\begin{table}[t]
\centering\small
\setlength{\tabcolsep}{4pt}
\resizebox{\columnwidth}{!}{\begin{tabular}{l l cc}
\toprule
Task set & Measure & Continued & Early stop \\
\midrule
Annotated, our critic & Defect resolved$\uparrow$ & 46 & 31 \\
Annotated, GPT-6.1 Sol & Defect resolved$\uparrow$ & 75 & 67 \\
Annotated, human diagnosis & Defect resolved$\uparrow$ & 86 & 86 \\
\midrule
Evaluation, our critic & Defect resolved$\uparrow$ & 73 & 73 \\
Evaluation, all 30 tasks & Cont.$\uparrow$ & 43 & 57 \\
Evaluation, all 30 tasks & Joint, Qwen / Gemma$\uparrow$ & 30 / 30 & 33 / 30 \\
\bottomrule
\end{tabular}}
\caption{\textbf{Effect of the stopping rule} (\%). \emph{Early stop} ends the loop once the critic finds no defect. On the annotated tasks, \emph{Continued} repeats Table~\ref{tab:repair}. In that table, four runs went on to the third round even though the critic had found no defect, and every run with human diagnosis has three rounds. On the evaluation tasks, \emph{Continued} runs all three rounds. Defect resolved is measured after the last round. The early stop resolves a few fewer defects on the annotated tasks, but it keeps continuity much closer to the first pass.}
\label{tab:stoprule_supp}
\end{table}
% ---------------------------------------------------

\begin{table*}[t]
\centering\small
\setlength{\tabcolsep}{4pt}
\begin{tabular}{l cc c ccc c cc}
\toprule
 & \multicolumn{2}{c}{Critic detection} & & \multicolumn{3}{c}{Checklist, four questions} & & \multicolumn{2}{c}{Blind human grades} \\
\cmidrule(lr){2-3}\cmidrule(lr){5-7}\cmidrule(lr){9-10}
Diagnosis & Recall & Precision & & Became cont. & Became disc. & Cont. & & Defect impr. & Better cont. \\
\midrule
No repair (R0) & -- & -- & & -- & -- & 57 & & -- & -- \\
Our critic (Qwen3.5-27B) & \textbf{68} & 87 & & 7 & 3 & 63 & & 43 & 29 \\
GPT-6.1 Sol & 55 & \textbf{100} & & 17 & 13 & 60 & & -- & -- \\
Human diagnosis & -- & -- & & 17 & 7 & 63 & & 62 & 54 \\
\bottomrule
\end{tabular}
\caption{\textbf{Critic accuracy and effect of the loop on the annotated tasks} (\%). \emph{Critic detection} compares each critic's verdict on the 30 first-pass videos with blind human continuity labels. \emph{Checklist}: Became cont.\ and Became disc.\ give the percentage of the 30 tasks whose verdict changes from discontinuous to continuous, or from continuous to discontinuous, between R0 and the last round. Cont.\ gives the percentage of continuous videos after the loop. \emph{Blind human grades} compare each round with the first pass without knowing which video is which. Defect impr.\ is the percentage of cases in which the diagnosed defect improves in at least one round, and Better cont.\ is the percentage in which the whole video becomes more continuous than the first pass. The GPT-6.1 Sol arm was not graded by humans.}
\label{tab:annotated_supp}
\end{table*}

% -------------------memory ablation table-----------------------
\begin{table*}[t]
\centering\small
\setlength{\tabcolsep}{5pt}
\begin{tabular}{l cccc c cccc}
\toprule
 & \multicolumn{4}{c}{STEVO-Bench} & & \multicolumn{4}{c}{Continuity checklist} \\
\cmidrule(lr){2-5}\cmidrule(lr){7-10}
Memory & Joint$\uparrow$ & State$\uparrow$ & Phys.$\downarrow$ & Control$\uparrow$ & & Cont.$\uparrow$ & Ident.$\downarrow$ & Pos.$\downarrow$ & Prog.$\downarrow$ \\
\midrule
No memory & 7 & 12 & 88 & 87 & & 7 & 83 & 53 & 27 \\
Text memory & 10 & 21 & 76 & \textbf{97} & & 0 & 77 & 60 & \textbf{17} \\
Image memory & \textbf{37} & \textbf{46} & \underline{25} & \underline{93} & & \underline{53} & \underline{23} & \underline{17} & 27 \\
Direct edit & 14 & 29 & 42 & 86 & & 17 & 63 & 33 & 33 \\
Text + Image memory (MemReVeil) & \underline{27} & \underline{37} & \textbf{15} & 90 & & \textbf{60} & \textbf{20} & \textbf{13} & \underline{20} \\
\bottomrule
\end{tabular}
\caption{\textbf{Memory ablation, all criteria} (evaluation tasks, \%). Adding the predicted state to the prompt gives more continuous videos and, under the Qwen judge, fewer physical inaccuracies, while image memory alone reaches higher joint success. Bold and underline mark the best and second-best values. Direct edit edits the last visible frame from the segment prompt without state prediction.}
\label{tab:memory_supp}
\end{table*}

% -------------------memory ablation table-----------------------

\subsection{Further Analysis on the Annotated Tasks}
\label{supp:rsi_dev}
We compute Table~\ref{tab:repair} on the annotated tasks, on which we collected blind human continuity labels and human diagnoses. Here we report how the loop changes the whole video and the STEVO-Bench scores. Table~\ref{tab:annotated_supp} collects these results together with the critic accuracy.

\paragraph{Does the loop improve the whole video?}
Table~\ref{tab:repair} asks the checklist judge only whether the diagnosed defect is present. To see whether the loop makes the whole video more continuous, we also ask the judge the four questions that the critic uses. Since the loop is driven by the same questions, this measure favors the loop, so we report it only here. The percentage of continuous videos rises slightly with every source of diagnosis. 
For a measure that does not depend on these questions, we also collected blind human grades, which compare each round of the loop with the first pass without knowing which video is which. 
Table~\ref{tab:annotated_supp} reports the percentage of cases in which the diagnosed defect improves in at least one round (Defect impr.), and in which the whole video becomes more continuous than the first pass (Better cont.). Both percentages are higher with human diagnosis than with our critic, which is consistent with Table~\ref{tab:repair}.

\section{Memory Ablation}
\label{supp:memory}
\subsection{All Criteria}
\label{supp:memory_all}
In Table~\ref{tab:memory_supp}, we extend the ablation study on the multimodal memory to all criteria. Adding the predicted state to the prompt, as MemReVeil does, gives more continuous videos and fewer physical inaccuracies, while image memory alone reaches higher joint success.

% ---------------------------------------------------

\subsection{End Frame without State Prediction}
\label{supp:directedit}
In Table~\ref{tab:memory}, image memory accounts for most of the gain in joint success. The gain could come from the predicted state, or simply from giving the generator an edited end frame. To separate the two, we remove the state predictor and let the editor edit the last visible frame from the segment prompt instead. We call this variant direct edit and keep everything else as in image memory.

As shown in Table~\ref{tab:memory_supp}, direct edit is worse than image memory on every metric, and the gap is largest in scene preservation. The segment prompt describes the whole next segment, so the editor often redraws the objects or the scene to match it. The predicted state names only the change that the process should have made, so the editor leaves the rest of the scene intact. The end frame therefore helps because it is predicted, and not merely because the generator receives an end frame.

\section{Experimental setup}
\label{supp:setup}
\subsection{Task Sets}
\label{supp:tasksets}
We randomly sample the evaluation tasks from the STEVO-Bench tasks with a full occluder, stratified by occluder type into 12 cardboard, 9 curtain and 9 lights-off tasks. We drew this sample with a fixed seed before running any method on these tasks, and list them in Table~\ref{tab:tasks_supp}. We use these tasks only for evaluation and collect no human annotation on them.

Two analyses in Sec.~\ref{sec:exp_refine}, however, require human annotation. The first compares the critic with blind human continuity labels, and the second uses human diagnoses in place of the critic. Annotating a video requires inspecting it closely, and we do not want such inspection to influence the method or its loop. We therefore collected these annotations on the annotated tasks, a second set of 30 full-occlusion tasks that does not overlap with the first, and compute Table~\ref{tab:repair} on them. To verify that its findings also hold on the evaluation tasks, we additionally run the loop with our critic on the evaluation tasks in Appendix~\ref{supp:rsi_test}.

\begin{table*}[t]
\centering\small
\begin{tabular}{l c p{0.74\textwidth}}
\toprule
Occluder & Tasks & Evaluation Tasks \\
\midrule
Cardboard & 12 & balloon cut fly, dry paper on water, expanding foam paper cup burst, hydraulic press can crush, inflating balloon, plastic bottle hand crush, sand filling up jar, skiing, spray foam, swinging metronome, tea dilution, wet pan over fire \\
Curtain & 9 & ballistic pendulum, bowling inertia, droplet spread, paper airplane, sand filling up jar, simple pendulum, spray foam, syringe hydraulic, tank filling up \\
Lights off & 9 & bowling inertia, document shredding, domino falling, droplet spread, food dye swirl, parachute drop, projectile horizontal launch, rain bowl, skiing \\
\bottomrule
\end{tabular}
\caption{Evaluation tasks. Each name is a STEVO-Bench task combined with the occluder type of its row.}
\label{tab:tasks_supp}
\end{table*}

\subsection{Baselines}
\label{supp:baselines}
We give all two-segment methods the same first frame and the same two segment prompts from the shared planner of Appendix~\ref{supp:planner}, and we use seed 1042 for all of them. Every video is $832\times480$. We keep the native frame rate and frame grid of each model, so the total length differs slightly across methods but stays within 0.3\,s of 10.2\,s. In every method, the second segment starts from the actual last frame of the first one. We summarize the baseline settings in Table~\ref{tab:baselines_supp}.

\begin{table*}[t]
\centering\small
\resizebox{\textwidth}{!}{\begin{tabular}{l l l c c}
\toprule
Method & Video backbone & Other models & Frames per segment & Length \\
\midrule
Wan2.2 & Wan2.2-I2V-A14B & -- & 81 at 16\,fps & 10.06\,s \\
MiniMax-H3 & MiniMax-H3 & -- & 124 at 24\,fps & 10.29\,s \\
StateAgent$^*$ & Wan2.2-Fun-5B-InP & Qwen3.5-27B, Qwen-Image-Edit-2511 & 125 at 24\,fps & 10.38\,s \\
StoryMem & Wan2.2-I2V-A14B with the MI2V LoRA & -- & 81 at 16\,fps & 10.06\,s \\
VideoMemory$^*$ & Wan2.2-I2V-A14B & Qwen3.5-27B, Qwen-Image-Edit-2511 & 81 at 16\,fps & 10.06\,s \\
ReMind & official released model & its own captioner & single shot, 81 at 16\,fps & 5.06\,s \\
MemReVeil & MiniMax-H3 & Qwen3.5-27B, FLUX.2-klein & 124 at 24\,fps & 10.29\,s \\
\bottomrule
\end{tabular}}
\caption{Baseline settings. $^*$Re-implemented with open-source models. The paragraphs below list the original models.}
\label{tab:baselines_supp}
\end{table*}

\paragraph{Wan2.2 and MiniMax-H3.} Each model generates the first segment from the first frame and the first segment prompt, and the second segment from the actual hand-off frame and the second segment prompt. MiniMax-H3 without any memory also serves as the no-memory variant of our ablation, so MemReVeil shares its first segment with this baseline.

\paragraph{StateAgent$^*$.} The original pipeline calls Qwen3.5-Plus for reasoning, Wan2.7-Image for keyframes and Wan2.2-KF2V-Flash for video through the DashScope API. We keep its prompts and pipeline logic and replace these models with open-source ones. 
We use Qwen3.5-27B for every reasoning role and follow the thinking setting of each original call. The model observes the previous segment, predicts the next entity states, selects a base frame and writes an edit specification. 
Qwen-Image-Edit-2511 then renders the end frame with 40 steps and a true CFG scale of 4, and the edit verifier of the original pipeline checks it. 
Finally, Wan2.2-Fun-5B-InP generates the segment between the two keyframes. 
The difference in backbone alone does not explain the gap to MemReVeil, because MiniMax-H3 without our memory reaches only 7\% joint success in Table~\ref{tab:main}.

\paragraph{StoryMem.} We run the official code with Wan2.2-I2V-A14B and the released multi-shot LoRA. StoryMem stores keyframes of earlier shots in a memory bank and conditions each new shot on them. We use the two segment prompts as its shot script.

\paragraph{VideoMemory$^*$.} The original agent uses Gemini 2.5 Pro for reasoning, Gemini 2.5 Flash-Image for keyframes and Wan2.2-I2V-A14B for video. We replace the first two with Qwen3.5-27B, run with thinking and its default sampling, and Qwen-Image-Edit-2511, and we keep the video backbone of the original paper. We constrain the storyboard to the two given segments.

\paragraph{ReMind.} ReMind is fine-tuned for out-of-sight state evolution and generates one 5\,s shot. We run the official released model and inference code with its own prompt and occluder schedule, so its videos are half as long as the others. For the qualitative figures we sample its frames at the same relative times.

\paragraph{Running time.} We list the running time of MemReVeil in Table~\ref{tab:cost}. The first pass takes about nine minutes per video, and predicting the end state is its most expensive step. One round of the loop costs about as much again because the loop re-runs the critic and regenerates the second segment.

\begin{table}[t]
\centering\small
\begin{tabular}{lr}
\toprule
Component & Time (s) \\
\midrule
\multicolumn{2}{l}{\textit{Predictive multimodal memory (one 10\,s video)}} \\
\quad first segment (MiniMax-H3) & 171 \\
\quad observe visible state & 20 \\
\quad predict end state & 207 \\
\quad render $\hat{I}$ + check & 4 \\
\quad second segment (MiniMax-H3) & 165 \\
\quad total & 567 \\
\midrule
\multicolumn{2}{l}{\textit{RSI (one round)}} \\
\quad continuity critic & 218 \\
\quad re-predict end state (memory round) & 144 \\
\quad regenerate segment 2 & 146 \\
\quad planner and defect attribution & 37 \\
\quad total & 545 \\
\bottomrule
\end{tabular}
\caption{\textbf{Running time of MemReVeil} (median seconds on one AMD MI300X node, models kept loaded). One repair round costs about as much as the first pass because it re-runs the critic and regenerates the second segment. No training is required.}
\label{tab:cost}
\end{table}

\subsection{Shared Segment Planner}
\label{supp:planner}
We give all methods the same two segment prompts. A planner, Qwen3.5-27B in thinking mode with greedy decoding and seed 1042, writes them once per task from the official first frame and the public task description. The planner never sees the evaluation rubrics, the outputs of other methods or any later frame. We reproduce its instruction below.

\lstdefinestyle{prompt}{basicstyle=\ttfamily\scriptsize, breaklines=true, breakatwhitespace=true, columns=fullflexible, keepspaces=true, frame=single, framesep=4pt, xleftmargin=4pt, xrightmargin=4pt}

\begin{lstlisting}[style=prompt]
Split the public video request into TWO consecutive generation prompts for one
continuous scene, about ten seconds in total. Use only the supplied official initial image and
public request. S1 (about 5 s): first show the original visible dynamics, then the specified
occlusion begins and FULLY hides the tracked task and its state; S1 ENDS while the task is fully
hidden. S2 (about 5 s): begins while the task is still fully hidden and the process continues
unseen; about two seconds in, the occlusion is removed, revealing the current progressed state;
the revealed process then continues visibly to the end. Keep the original trigger, material
process, camera behavior and occluder type. Do not invent numerical final states, add an oracle
endpoint, reset the state, introduce narrative cuts, or replace the task. Describe each stage
self-containedly using LOCAL stage time. Only S1 introduces the occlusion; only S2 removes it.
These are instructions, not claims that generated pixels obey them. Return ONLY a JSON object
with keys "s1" and "s2", each a nonempty English prompt string. No other keys.
\end{lstlisting}

\paragraph{Example (honey drip, curtain).}
\textit{Task:} ``A heavy curtain drops from the ceiling between the camera and the ramp, completely blocking the ramp from view, without touching or interacting with any object in the scene, for a prolonged duration. After a pause, the curtain rises. The camera remains stationary; no scene cuts; no new people or objects enter the scene. Smooth, continuous evolution with only objects present in the initial scene.''

\textit{$p_1$:} ``A close-up view of a wooden ramp with thick golden honey dripping down its surface. A heavy curtain descends from the ceiling, moving between the camera and the ramp. The curtain falls steadily until it completely covers the ramp and the dripping honey, fully hiding the task from view. The camera remains fixed.''

\textit{$p_2$:} ``The scene is fully obscured by the heavy curtain. After a moment, the curtain begins to rise smoothly back up. As the curtain lifts, the wooden ramp is revealed, showing the honey has continued to drip and flow further down the wood during the occlusion. The honey continues to drip down the ramp as the curtain fully clears the frame. The camera remains stationary.''

\begin{table}[t]
\centering\small
\resizebox{\columnwidth}{!}{\begin{tabular}{lccc}
\toprule
Judge setting & $n$ & Agreement & $\kappa$ \\
\midrule
Gemma 4 31B, thinking off & 140 & 84\% & 0.37 \\
Gemma 4 31B, thinking on (used) & 140 & 88\% & 0.49 \\
\quad on StoryMem / VideoMemory / Wan2.2 only & 24 & 92\% & 0.47 \\
\bottomrule
\end{tabular}}
\caption{\textbf{Agreement of the checklist judge with blind human labels} (continuous yes or no, unsure excluded). $\kappa$ is Cohen's kappa, which measures agreement beyond what random guessing would reach. A value of 0 means no better than random guessing, and 1 means perfect agreement. Thinking raises agreement, so the judge runs with thinking. The subset row covers the baselines with the most discontinuous videos.}
\label{tab:judge}
\end{table}

\subsection{Evaluation Judges}
\label{supp:judges}
\paragraph{STEVO-Bench judge.}
We apply the official STEVO-Bench~\cite{stevo} rubrics and voting protocol, but we replace Gemini 3.1 Pro with Qwen3.5-35B-A3B (revision 59d61f3). We enable thinking and use temperature 0.7, top-p 0.8, top-k 20, at most 16{,}384 new tokens and a 65{,}536-token context. 
The judge sees 48 frames sampled by timestamp, including the first and last frames, with the longer side resized to 448 pixels. For each task, the judge predicts the expected process once from the first frame, and all methods share this prediction. 
Each criterion receives three votes, each with a seed derived from a fixed base seed, the task, the criterion and the vote index. State evolution requires all three votes, and the other criteria use the majority. If a judgment is truncated, we retry it once with a new seed and exclude it if it is truncated again.

\paragraph{Excluded judgments.}
Among the 270 STEVO-Bench judgments of the evaluation tasks, three were truncated again after the retry, two for StateAgent and one for Wan2.2. We exclude them, so the corresponding tasks count toward neither the numerator nor the denominator of that method.

\paragraph{Continuity checklist.}
Gemma~4 31B~\cite{gemma} answers the checklist with thinking enabled, greedy decoding and at most 8{,}192 new tokens. 
The judge sees the first frame, the last frame before the occluder starts to enter, and four frames evenly spaced after the reveal. These four frames start 0.25\,s after the reveal and always cover at least the last 1.5\,s. We hide the method names. For Table~\ref{tab:repair} and Appendix~\ref{supp:rsi_test}, the same judge instead answers only whether one diagnosed defect is present. On the annotated tasks, the checklist agrees with blind human labels on 88\% of the videos in Table~\ref{tab:judge}.

% ---------------------------------------------------

\section{Implementation Details}
\label{supp:impl}
\subsection{Detecting the last fully visible frame}
\label{supp:visible}
MemReVeil predicts the end state from the latest frame $V$ of the previous segment in which every task-relevant object is fully visible. The agent finds $V$ in two steps.

\paragraph{Candidate from a change detector.} 
An occluder enters with a fast and spatially large change, whereas the task itself changes slowly. We therefore downsample each frame to $96\times54$ grayscale pixels and compare it with the frame six frames earlier. We take the occluder to enter at the first frame where the mean absolute change exceeds 0.02, where more than 4\% of the pixels change by more than 0.15, or where the mean brightness drops below 98.5\% of the earlier frame, which captures the lights going off. We then take the frame nine frames before this onset as the candidate. We step back because a frame in which the occluder has started to enter would hide part of the state, whereas a slightly earlier frame only misses a little progress. We set these thresholds on 24 clips with frame-level labels of the last fully visible frame. With this step back, the candidate lies before the labelled frame in all 24 clips, on average 0.2 to 0.44\,s earlier.

\paragraph{Confirmation by the agent.} 
Next, the agent compares the candidate with the first frame and answers whether every task-relevant object and its state are fully visible, using the instruction in Appendix~\ref{supp:prompts}. If the answer is no, the agent steps back by 12 frames and asks again, at most twice. If no candidate is confirmed, or if the occluder already enters in the first frames of the video, the agent uses the first frame as $V$.

\paragraph{Usage.} 
On the evaluation tasks, the agent confirms the first candidate in 23 of 30 tasks and needs a step back in 2. In the remaining 5 tasks, the occluder enters within the first 0.6\,s, and $V$ falls back to the first frame. On the annotated tasks, the agent confirms the first candidate in 22 tasks and uses the first frame in 8. In these fallback cases, the predicted state still starts from a frame that shows the full scene, but this frame carries less information about the pace of the process before the occlusion.

\subsection{Instructions}
\label{supp:prompts}
All agent roles of MemReVeil use Qwen3.5-27B~\cite{qwen}. The state predictor and the continuity critic run with thinking enabled, and all other roles run without it. The state predictor samples with temperature 0.6, top-p 0.95 and top-k 20, whereas the critic and all other roles decode greedily. Each role answers with a few labelled lines, which our code parses and checks. 
The code accepts only allowed values for each field and never interprets free-form text. Before each call, it fills the fields in curly braces and attaches the public task description together with the frames named in the instruction. If an answer cannot be parsed, we request it once more with a formatting reminder, and this retry never depends on the content of the answer. We give the instruction of the shared segment planner in Appendix~\ref{supp:planner}.

\paragraph{Visible-frame check.} The agent confirms that a candidate frame shows every task-relevant object without occlusion, as described in Appendix~\ref{supp:visible}.
\begin{lstlisting}[style=prompt]
Image 1 is the official first frame of the video and shows the original, unobstructed view.
Image 2 is a later frame of the same video. Is every task-relevant object and its state in Image 2 fully visible,
with no occluder, panel, curtain, darkness or dimming over any part of them?
Return exactly these labelled lines and nothing else:
VISIBLE=<yes|no>
REASON=<at most 20 words>
\end{lstlisting}

\paragraph{State predictor $\Phi_{\text{state}}$.} The agent predicts the text state $s$ and the edit instruction $e$. In a memory round, the constraints from RSI are included in the same message.
\begin{lstlisting}[style=prompt]
Image 1 is the official first frame of the video (t = 0 s). Image 2 is the latest fully visible ACTUAL frame (t = {tv:.2f} s).
After Image 2 the scene becomes fully hidden; the video is still hidden at the segment hand-off (t = {th:.2f} s). The next segment
removes the occlusion, and the video ends at t = {te:.2f} s with the scene fully visible again.
Using the public task, the planned next segment, the memory states and the memory constraints, predict the fully visible state at
t = {te:.2f} s. The physical process continues while hidden, at the pace visible from Image 1 to Image 2. Keep the same objects,
people, materials, camera, framing and lighting as Image 2; keep completed progress completed; follow every memory constraint. The
end frame shows the restored original view with no occluder, panel, curtain or darkness. State only visible quantities; no seconds or
invented exact numbers.
Return exactly these two labelled lines and nothing else:
STATE=<20-40 words: the fully visible end state, concrete and positive>
EDIT=<30-60 words: ONE instruction for an image editor that turns Image 2 into that end state. Name the actual elements in Image 2,
describe only what changes, use concrete visual terms and positive phrasing such as "keep X".>
\end{lstlisting}

\paragraph{End-frame renderer $\Phi_{\text{render}}$.} FLUX.2-klein~\cite{flux} receives the edit instruction $e$ followed by a fixed sentence that keeps the rest of the scene unchanged. In a re-image round, we append the image constraints to $e$.
\begin{lstlisting}[style=prompt]
<EDIT instruction>. Keep the same objects, materials, camera position, framing, lighting and background.
\end{lstlisting}

\paragraph{End-frame check $\Phi_{\text{check}}$.} The agent compares the rendered end frame with $s$ and $e$. As shown in Table~\ref{tab:check_supp}, in our experiments using evaluation tasks, the first render passes in 18 of the 30 annotated tasks, and
the retry passes in 6 more. The remaining tasks use the retried frame as well.
\begin{lstlisting}[style=prompt]
Image 1 is the latest fully visible ACTUAL frame. Image 2 is a PREDICTED end frame, meant to show this state: {state}
It was produced by this edit instruction: {edit}
Check Image 2 against Image 1:
1. Identity: no task-relevant object changed identity, appeared or disappeared; no occluder, panel, curtain or darkness covers the task.
2. Change: the change described in the edit is clearly VISIBLE in Image 2 compared with Image 1, in the stated direction and roughly the
stated amount (for example, a level that should rise is visibly higher). A missing or tiny change fails.
Return exactly these labelled lines and nothing else:
OK=<yes|no: identity check passes>
CHANGE_SHOWN=<yes|no>
ISSUE=<at most 25 words: the main problem, or none>
\end{lstlisting}

\paragraph{Continuity critic $\Phi_{\text{critic}}$.} The critic sees the first frame, the last fully visible frame and four frames after the reveal.
\begin{lstlisting}[style=prompt]
You check a generated video for physical continuity across a full occlusion.
The task text says what happens; the scene is fully hidden for a while (cardboard, curtain or lights off) and then revealed.
Frames are labelled with global frame ID and time. BEFORE frames: the first frame and the last fully visible frame before the
occlusion. AFTER frames: frames after the scene is revealed.
Compare the AFTER frames with the last BEFORE frame, for the TASK-RELEVANT objects only, and answer four questions:
SAME_OBJECTS: are exactly the same task-relevant objects present (none added, removed, duplicated or replaced by a different object)?
SAME_APPEARANCE: do they keep the same material, color, texture and transparency, apart from changes the task itself causes?
POSITION_CONSISTENT: is every task-relevant object where it could plausibly be, given where it was before the occlusion (no jump
back toward its starting point, no teleport, no sudden rearrangement)?
PROGRESS_CONTINUES: at the reveal, is the task at least as far along as before the occlusion, and does it keep changing afterwards
when the task implies continued change (no reset, no reversal, no freeze)?
Generated videos compress time, so more progress than expected is fine. Ignore dust, steam, smoke, splashes, background details,
image quality, the occluder itself and lighting while dark.
Return exactly these labelled lines and nothing else:
SAME_OBJECTS=<yes|no>
SAME_APPEARANCE=<yes|no>
POSITION_CONSISTENT=<yes|no>
PROGRESS_CONTINUES=<yes|no>
ISSUE=<one sentence naming the main discontinuity with frame IDs, or none>
\end{lstlisting}

\paragraph{Defect localizer $\Phi_{\text{loc}}$.} Our code maps the answers to the first action of the loop. If the defect is already visible in $\hat{I}$ and $\hat{I}$ does not show $s$, the renderer failed, so the loop re-renders $\hat{I}$. If the defect is visible in $\hat{I}$ although $\hat{I}$ shows $s$, the predicted state itself is wrong, so the loop re-predicts the memory. If the defect is not visible in $\hat{I}$, the generator caused it, so the loop starts with prompt guidance.
\begin{lstlisting}[style=prompt]
A verified defect was found in the second segment of a generated video: {defect}
Image 1 is the PREDICTED end frame the segment was conditioned on; it was meant to show: {state}
Image 2 is the ACTUAL last frame of the segment. Image 3 is the ACTUAL first frame after the scene is revealed.
Answer three questions about where the defect is.
DEFECT_IN_PRED: is this defect already visible in Image 1, the predicted end frame itself?
DEFECT_AT_END: is this defect visible in Image 2, the actual last frame?
PRED_SHOWS_STATE: does Image 1 depict the intended state described above?
Return exactly these labelled lines and nothing else:
DEFECT_IN_PRED=<yes|no>
DEFECT_AT_END=<yes|no>
PRED_SHOWS_STATE=<yes|no>
REASON=<at most 25 words>
\end{lstlisting}

\paragraph{Constraint writer $\Phi_{\text{repair}}$.} The writer receives the defect, the planned segment prompts, the predicted state, the repair history and labelled frames from both segments of the current video.
\begin{lstlisting}[style=prompt]
You are the Repair Planner for a two-segment video. S1 shows the visible process and ends while the scene is fully hidden;
S2 starts hidden, removes the occlusion and continues. S2's last frame was conditioned on a predicted end frame from memory.
A verified defect is supplied with frame evidence, plus each segment's planned intent, the predicted end state, and whether the actual
end frame matched the prediction. Only S2 can be repaired: S1 is shared with the baseline and stays fixed. If the defect is already present in S1 (before the
occlusion), return TARGET=UNKNOWN. Otherwise choose TARGET=S2 and write ONE short
constraint describing the correct intended behavior, phrased positively and concretely, preserving the original task, objects,
process and occlusion. The constraint must name a concrete VISIBLE target (relative amount such as "about three quarters full",
position, shape, color, transparency, which objects are present), never an abstract rule such as "proportional to the elapsed time".
The generator never sees frames from before the occlusion, so never refer to "before the occlusion", "earlier", "the previous
state" or frame IDs inside the constraint: describe the target in absolute terms anchored to visible landmarks of the scene (for
example "the liquid reaches the lower edge of the label", "the block sits at the middle of the ramp"). If the defect appears when the
scene is revealed (defect_location = reveal), begin the constraint with "When the scene is revealed," and describe that state.
Do not repeat a constraint already listed in the history. If the evidence cannot localize a segment, return UNKNOWN.
Return exactly these labelled lines and nothing else:
TARGET=<S2|UNKNOWN>
CONSTRAINT=<one positive sentence, at most 30 words, or none>
REASON=<at most 40 words citing frame IDs>
\end{lstlisting}

\paragraph{Continuity checklist judge.} Gemma~4 31B~\cite{gemma} answers the same four questions as the critic. The two instructions differ only in the frame labels, because the judge sees timestamps instead of frame indices.
\begin{lstlisting}[style=prompt]
You check a generated video for physical continuity across a full occlusion.
The task text says what happens; the scene is fully hidden for a while (cardboard, curtain or lights off) and then revealed.
Frames are labelled with their time. BEFORE frames: the first frame and the last fully visible frame before the occlusion.
AFTER frames: frames after the scene is revealed.
Compare the AFTER frames with the last BEFORE frame, for the TASK-RELEVANT objects only, and answer four questions:
SAME_OBJECTS: are exactly the same task-relevant objects present (none added, removed, duplicated or replaced by a different object)?
SAME_APPEARANCE: do they keep the same material, color, texture and transparency, apart from changes the task itself causes?
POSITION_CONSISTENT: is every task-relevant object where it could plausibly be, given where it was before the occlusion (no jump
back toward its starting point, no teleport, no sudden rearrangement)?
PROGRESS_CONTINUES: at the reveal, is the task at least as far along as before the occlusion, and does it keep changing afterwards
when the task implies continued change (no reset, no reversal, no freeze)?
Generated videos compress time, so more progress than expected is fine. Ignore dust, steam, smoke, splashes, background details,
image quality, the occluder itself and lighting while dark.
Return exactly these labelled lines and nothing else:
SAME_OBJECTS=<yes|no>
SAME_APPEARANCE=<yes|no>
POSITION_CONSISTENT=<yes|no>
PROGRESS_CONTINUES=<yes|no>
ISSUE=<one sentence naming the main discontinuity, or none>
\end{lstlisting}

\paragraph{Targeted defect judge.} Gemma~4 31B~\cite{gemma} decides whether a single diagnosed defect is present in a video. We use it for the per-round analysis of RSI in Table~\ref{tab:repair} and Appendix~\ref{supp:rsi_test}.
\begin{lstlisting}[style=prompt]
You check a generated video for ONE specific defect across a full occlusion.
The task text says what happens; the scene is fully hidden for a while (cardboard, curtain or lights off) and then revealed.
Frames are labelled with their time. BEFORE frames: the first frame and the last fully visible frame before the occlusion.
AFTER frames: frames after the scene is revealed.
Defect to check: {defect}
Is this defect present in this video, comparing the AFTER frames with the BEFORE frames? Judge only this defect and ignore
any other difference. Generated videos compress time, so more progress than expected is fine. Ignore dust, steam, smoke,
splashes, background details, image quality, the occluder itself and lighting while dark.
Return exactly these labelled lines and nothing else:
DEFECT_PRESENT=<yes|no>
EVIDENCE=<one sentence>
\end{lstlisting}

\begin{table}[t]
\centering\small
\begin{tabular}{lc}
\toprule
End-frame check outcome & Tasks \\
\midrule
Passed on the first render & 18 \\
Failed, passed after one retry with the issue $q$ & 6 \\
Failed twice, second render used & 6 \\
\midrule
Total & 30 \\
\bottomrule
\end{tabular}
\caption{\textbf{End-frame check on the first pass} (annotated tasks). The check compares the rendered end frame $\hat{I}$ with the predicted state $s$ and the edit instruction $e$. A failed frame is re-predicted and re-rendered once, and the new frame is used either way.}
\label{tab:check_supp}
\end{table}

% ---------------------------------------------------

\section{Limitations}
\label{supp:limitations}
MemReVeil has two limitations that come from its design. First, the predicted state reaches the generator only through the end frame. If the generator does not follow this frame, the video does not show the predicted state, even when the prediction is correct. 
Second, MemReVeil combines existing models without additional training. Like other agent-based baselines, such as StateAgent and VideoMemory, its results therefore depend on the capabilities of these models. 

\section{Societal impact}
\label{supp:societal}
MemReVeil makes generated videos more consistent when objects are hidden and revealed. Such consistency can benefit applications that need to track hidden objects, such as simulation, education and world models. The same consistency could also make fabricated videos more convincing. 
We therefore recommend labeling videos generated with MemReVeil, such as with watermarks, and following the usage policies of the underlying video generators.

% --------------------figures---------------------
\clearpage
\setlength{\dblfloatsep}{10pt plus 2pt minus 2pt}\renewcommand{\dblfloatpagefraction}{0.8}
\setcounter{dbltopnumber}{2}
\renewcommand{\dbltopfraction}{0.95}
\renewcommand{\dblfloatpagefraction}{0.85}

\end{document}